\pdfoutput=1
\documentclass[10pt, letterpaper]{article}

\usepackage[margin=0.92in, top=0.85in, bottom=0.88in]{geometry}
\usepackage[T1]{fontenc}
\usepackage[utf8]{inputenc}
\usepackage{mathpazo}
\usepackage[scaled=0.92]{helvet}
\usepackage{amsmath,amssymb,amsfonts}
\usepackage{mathtools}
\usepackage{graphicx}
\usepackage{booktabs}
\usepackage{multirow}
\usepackage{colortbl}
\usepackage{xcolor}
\usepackage{tcolorbox}
\usepackage{titlesec}
\usepackage{enumitem}
\usepackage{algorithm}
\usepackage{algorithmic}
\usepackage{caption}
\usepackage{placeins}
\usepackage{hyperref}
\usepackage{cite}
\usepackage{tikz}
\usetikzlibrary{arrows.meta, positioning, shapes.geometric, calc}

\definecolor{accent}{RGB}{30, 63, 168}       
\definecolor{accentlight}{RGB}{46, 96, 204}  
\definecolor{accentsoft}{RGB}{238, 242, 252} 
\definecolor{accentborder}{RGB}{184, 200, 242}
\definecolor{warmaccent}{RGB}{176, 30, 58}   
\definecolor{warmsoft}{RGB}{252, 240, 243}   
\definecolor{mintaccent}{RGB}{13, 122, 95}   
\definecolor{mintsoft}{RGB}{235, 248, 244}   
\definecolor{slate}{RGB}{65, 78, 96}         

\newcommand{\sg}{\operatorname{sg}}
\newcommand{\lwam}{\ensuremath{\mathrm{L}^2\mathrm{WAM}}}
\newcommand{\lwampair}{\ensuremath{\mathrm{L}^2\mathrm{WAM}\text{-Pair}}}
\newcommand{\oursrow}{\rowcolor{accentsoft}}

\hypersetup{
  colorlinks=true,
  linkcolor=accent,
  citecolor=accent!85!black,
  urlcolor=accent,
}

\titleformat{\section}{\large\sffamily\bfseries\color{accent}}{\thesection}{0.7em}{}
\titleformat{\subsection}{\normalsize\sffamily\bfseries\color{slate}}{\thesubsection}{0.6em}{}
\titlespacing*{\section}{0pt}{13pt plus 3pt minus 2pt}{5pt plus 1pt}
\titlespacing*{\subsection}{0pt}{9pt plus 2pt minus 1pt}{3.5pt plus 1pt}

\begin{document}

\begin{center}
  {\color{accent}\rule{\textwidth}{1.6pt}}\\[9pt]
  {\LARGE\sffamily\bfseries L\textsuperscript{2}WAM: Looped Latent World Action Models with\\[3pt]
  Warm-Start Replanning for Manipulation}\\[8pt]
  {\color{accent}\rule{\textwidth}{0.7pt}}\\[10pt]
  {\normalsize\sffamily\bfseries Jeong-Jung Kim$^{1,\dagger}$ \quad Dooyeol Koh$^{1}$ \quad Changki Sung$^{1}$ \quad Chang-Hyun Kim$^{1}$}\\[4pt]
  {\small $^{1}$Department of AI Machinery, Korea Institute of Machinery and Materials (KIMM), Daejeon, Republic of Korea \quad $^{\dagger}$Corresponding Author}
\end{center}
\vspace{4pt}

\begin{tcolorbox}[
  colback=accentsoft,
  colframe=accentborder,
  boxrule=0.7pt,
  arc=5pt,
  left=12pt, right=12pt, top=10pt, bottom=9pt
]
\begin{center}
  {\normalsize\sffamily\bfseries\color{accent} Abstract}
\end{center}
\vspace{-2pt}
\small
Action-chunking visuomotor policies achieve high manipulation accuracy by predicting multi-step trajectories; however, executing full chunks open-loop delays visual feedback when contacts slip, objects shift, or external disturbances occur. Frequent closed-loop replanning restores responsiveness, yet existing vision-language-action (VLA) and world action models (WAMs) rely on heavy multi-billion-parameter or video-diffusion backbones, omit future prediction at test time, or denoise every replanned chunk from scratch. We present \textbf{\lwam{}} (\emph{Looped Latent World Action Models}), a compact $0.2\text{B}$ architecture ($53\text{--}54\text{M}$ trainable policy parameters; $0.46\,\text{GB}$ peak GPU memory) for real-time closed-loop control. At each replanning step, \lwam{} predicts future spatial visual features in a frozen latent space in one pass, then iterates a compact weight-shared action Transformer over cached multimodal key-value projections to progressively refine action velocities with flexible inference depth and no post-hoc distillation. Across consecutive cycles, it carries over the unexecuted prefix of the previous chunk, aligns it to the updated robot state, and warm-starts flow integration under fresh visual predictions—halving ODE steps while keeping trajectories smooth. On the four single-arm LIBERO suites (2,000 rollouts/setting), a single $0.2\text{B}$ checkpoint achieves \textbf{97.7\%} average success (\textbf{98.0\% on Long}) in \textbf{14.3\,ms} (69.9\,Hz on a single desktop GPU)—surpassing $3\text{B}$ $\pi_{0.5}$ ($96.9\%$), $7\text{B}$ OpenVLA-OFT ($97.1\%$), and concurrent $0.58\text{B}$ LoopedWAM ($96.1\%$)—and lifts short-interval ($k{=}4$) accuracy by $+7.7$\,pp to \textbf{96.0\%} in 22.3\,ms. Under $20\,\text{Hz}$ mid-grasp perturbations, warm-started looping raises recovery by $+11.0$\,pp to \textbf{87.0\%} ($p{=}0.019$) with $3{\times}$ shorter reaction delay (100\,ms). On 12 bimanual RoboTwin~2.0 tasks trained from scratch (600 demos), the same $0.2\text{B}$ model reaches \textbf{76.7\%} at \textbf{27.0\,ms} (37\,Hz)—gaining $+14.2$\,pp over open-loop chunking ($p{=}0.0076$) and $+6.7$\,pp from fixed-parameter looping ($L{=}1{\to}2$)—while a single-block variant recovers \textbf{97.5\%} of a $3{\times}$-larger depth-matched unrolled baseline.

\vspace{6pt}
\noindent{\color{accentborder}\rule{\linewidth}{0.4pt}}\\[4pt]
{\footnotesize\sffamily
\textbf{Project Page:} \href{https://llwam.github.io}{\texttt{https://llwam.github.io}} \qquad
\textbf{Contact:} \href{mailto:rightcore@kimm.re.kr}{\texttt{rightcore@kimm.re.kr}}
}
\end{tcolorbox}

\section{Introduction}
\label{sec:intro}

Action chunking is the standard formulation for modern visuomotor and vision-language-action (VLA) policies~\cite{zhao2023act,chi2023diffusion,black2024pi0,intelligence2025pi05,kim2025openvlaoft}. Predicting multi-step action sequences reduces compounding single-step errors and captures multimodal demonstrations. However, executing entire chunks open-loop delays visual feedback when contacts slip, objects shift, or external disturbances occur. Replanning at short closed-loop intervals restores responsiveness, yet requires fast inference within every control cycle.

World Action Models (WAMs) strengthen visuomotor control by jointly predicting future visual states alongside actions~\cite{du2023unipi,chen2026lawam}. Still, existing VLA and WAM frameworks remain poorly suited to compact, real-time closed-loop control: pixel-space video predictors require heavy generative compute, multi-billion-parameter backbones introduce high latency ($>150\,\text{ms}$) and large memory footprints, and stacking unshared layers couples effective depth directly to parameter count. Moreover, regenerating every replanned chunk from pure Gaussian noise ($t{=}0$) wastes ODE evaluations on near-term motions planned milliseconds earlier. This motivates our main question: \emph{when replanning at short closed-loop intervals, can explicit latent visual prediction, weight-shared Transformer looping, and warm-start flow reuse match much larger policies while running at real-time rates on a single desktop GPU?}

\begin{figure}[t]
\centering
\resizebox{\textwidth}{!}{%
\begin{tikzpicture}[
    font=\footnotesize\sffamily,
    card/.style={rounded corners=4pt, line width=0.8pt},
    hdr/.style={font=\scriptsize\sffamily\bfseries, text=white, rounded corners=2.5pt, inner xsep=5pt, inner ysep=2.2pt, align=center},
    sub/.style={font=\scriptsize\sffamily, text=slate, align=center},
    arrow/.style={-{Stealth[length=2.1mm]}, line width=0.85pt, color=slate},
]
\draw[card, fill=gray!6, draw=slate!45] (0, 0) rectangle (2.65, 2.75);
\node[hdr, fill=slate, minimum width=2.35cm] at (1.325, 2.43) {Inputs (Cycle $t$)};
\node[draw=slate!45, fill=white, rounded corners=2.5pt, minimum width=2.25cm, minimum height=0.68cm, align=center, font=\scriptsize\sffamily] at (1.325, 1.62) {\textbf{Multi-View RGB} $o_t$\\\& Robot State $s_t$};
\node[draw=slate!45, fill=white, rounded corners=2.5pt, minimum width=2.25cm, minimum height=0.45cm, align=center, font=\scriptsize\sffamily] at (1.325, 0.88) {\textbf{Instruction} $l$};
\node[sub] at (1.325, 0.28) {\scriptsize Frozen Encoders $f_\psi, g_\xi$};

\draw[card, fill=warmsoft!75, draw=warmaccent!80] (3.20, 0) rectangle (7.45, 2.75);
\node[hdr, fill=warmaccent, minimum width=3.95cm] at (5.325, 2.43) {1. Latent Future Prediction};
\begin{scope}[shift={(3.52, 1.02)}]
    \foreach \x in {0, 0.28, 0.56} {
        \foreach \y in {0, 0.28, 0.56} {
            \draw[fill=white, draw=slate!45, line width=0.4pt] (\x, \y) rectangle (\x+0.26, \y+0.26);
        }
    }
    \draw[fill=accent!70, draw=accent, line width=0.45pt] (0.0, 0.28) rectangle (0.26, 0.54);
    \draw[fill=accent!45, draw=accent, line width=0.45pt] (0.28, 0.28) rectangle (0.54, 0.54);
    \node[font=\tiny\sffamily\bfseries, text=slate] at (0.41, -0.18) {Now $u_t$};
\end{scope}
\draw[arrow, color=warmaccent, line width=0.95pt] (4.50, 1.44) -- node[above, font=\scriptsize\sffamily\bfseries, text=warmaccent]{$W_\omega$} node[below, font=\tiny\sffamily, text=slate]{1 pass} (5.72, 1.44);
\begin{scope}[shift={(5.86, 1.02)}]
    \foreach \x in {0, 0.28, 0.56} {
        \foreach \y in {0, 0.28, 0.56} {
            \draw[fill=white, draw=warmaccent!45, line width=0.4pt] (\x, \y) rectangle (\x+0.26, \y+0.26);
        }
    }
    \draw[fill=warmaccent!75, draw=warmaccent, line width=0.45pt] (0.28, 0.56) rectangle (0.54, 0.82);
    \draw[fill=warmaccent!50, draw=warmaccent, line width=0.45pt] (0.56, 0.56) rectangle (0.82, 0.82);
    \node[font=\tiny\sffamily\bfseries, text=warmaccent] at (0.41, -0.18) {Future $\hat{u}_{t+T}$ ($\Delta$)};
\end{scope}
\node[sub] at (5.325, 0.28) {\scriptsize Feature foresight · No video generation};

\draw[card, fill=accentsoft!80, draw=accent!85] (8.00, 0) rectangle (12.35, 2.75);
\node[hdr, fill=accent, minimum width=4.05cm] at (10.175, 2.43) {2. Looped Action Refinement};
\node[draw=accent, fill=white, rounded corners=3pt, line width=0.9pt, minimum width=2.85cm, minimum height=0.64cm, align=center, font=\scriptsize\sffamily] (ltf) at (10.175, 1.20) {\textbf{Shared $M$-Block TF}\\{\tiny $v^{(1)} \to \cdots \to v^{(L)}$}};
\draw[arrow, color=accent, line width=1.0pt, rounded corners=4pt]
    ($(ltf.north)+(0.82,0)$) -- ++(0, 0.36) -|
    node[pos=0.25, above=1pt, font=\tiny\sffamily\bfseries, text=accent]{$\times L$ shared loops (coarse $\to$ fine)}
    ($(ltf.north)+(-0.82,0)$);
\node[draw=mintaccent!80, fill=mintsoft, rounded corners=2pt, inner xsep=4pt, inner ysep=1.2pt, font=\tiny\sffamily\bfseries, text=mintaccent] at (10.175, 0.62) {Cached Multimodal KV (projected once)};
\node[sub] at (10.175, 0.25) {\scriptsize Compact 0.2B · Flexible depth $L$};

\draw[card, fill=mintsoft!75, draw=mintaccent!80] (12.90, 0) rectangle (17.25, 2.75);
\node[hdr, fill=mintaccent, minimum width=4.05cm] at (15.075, 2.43) {3. Warm-Start Replanning};
\node[font=\tiny\sffamily\bfseries, text=slate, anchor=east] at (13.85, 1.85) {Prev:};
\draw[fill=gray!25, draw=slate!50, line width=0.45pt] (13.90, 1.69) rectangle (14.70, 2.01);
\node[font=\tiny\sffamily, text=slate] at (14.30, 1.85) {$k$ done};
\draw[fill=accent!80, draw=accent, line width=0.45pt] (14.70, 1.69) rectangle (17.02, 2.01);
\node[font=\tiny\sffamily\bfseries, text=white] at (15.86, 1.85) {$T{-}k$ unexecuted prefix};
\draw[arrow, color=accent, line width=0.8pt] (15.86, 1.66) -- node[right, font=\tiny\sffamily, text=accent]{carry over \& align} (15.05, 1.24);
\node[font=\tiny\sffamily\bfseries, text=slate, anchor=east] at (13.85, 1.00) {Next:};
\draw[fill=accent!80, draw=accent, line width=0.45pt] (13.90, 0.84) rectangle (16.22, 1.16);
\node[font=\tiny\sffamily\bfseries, text=white] at (15.06, 1.00) {Prefix ($t_{\text{w}}{>}0$)};
\draw[fill=warmsoft, draw=warmaccent!80, line width=0.45pt] (16.22, 0.84) rectangle (17.02, 1.16);
\node[font=\tiny\sffamily\bfseries, text=warmaccent] at (16.62, 1.00) {New};
\node[sub] at (15.075, 0.28) {\scriptsize $2{\times}$ fewer ODE steps · 20--70\,Hz};

\draw[arrow] (2.65, 1.44) -- node[above, font=\tiny\sffamily]{$u_t, e_l$} (3.20, 1.44);
\draw[arrow] (7.45, 1.44) -- node[above, font=\tiny\sffamily]{$\sg[\hat{u}]$} (8.00, 1.44);
\draw[arrow] (12.35, 1.44) -- node[above, font=\tiny\sffamily]{$\hat{a}$} (12.90, 1.44);

\draw[arrow, color=accent, line width=0.95pt]
    (15.075, 0) -- (15.075, -0.34) --
    node[below, font=\scriptsize\sffamily\bfseries, text=accent]{Next replanning cycle: warm-start ODE with state-aligned prefix (36--50\% lower latency)}
    (10.175, -0.34) -- (10.175, 0);
\end{tikzpicture}%
}
\vspace{6pt}

\includegraphics[width=0.94\textwidth]{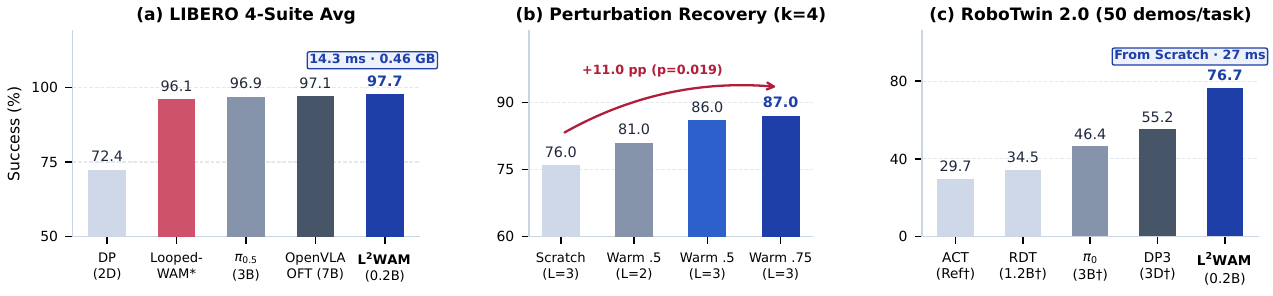}
\caption{\textbf{\lwam{} at a glance.} \emph{Top:} Intuitive three-stage pipeline of our compact $0.2\text{B}$ ($53\text{--}54\text{M}$ policy) model: (1) single-pass latent future prediction without video synthesis, (2) weight-shared looped action refinement over cached multimodal KV projections, and (3) state-aligned warm-start replanning that carries over unexecuted prefix actions to halve ODE steps. \emph{Bottom:} Cross-benchmark highlights across (a) LIBERO 4-Suite average (2,000 rollouts; $^*$LoopedWAM~\cite{dao2026loopedwam}, $0.58\text{B}$ policy excl.\ frozen video VAE/text encoder), (b) $20\,\text{Hz}$ mid-grasp perturbation recovery ($k{=}4$, 100 paired trials), and (c) RoboTwin~2.0 bimanual manipulation under 50 demos/task (12 tasks trained from scratch; $^{\dagger}$50-task Clean averages~\cite{chen2025robotwin2} shown for reference).}
\label{fig:glance}
\end{figure}

To answer this question, we introduce \textbf{\lwam{}} (\emph{Looped Latent World Action Models}, Figure~\ref{fig:glance}), a compact $0.2\text{B}$ architecture ($53\text{--}54\text{M}$ trainable policy parameters; $0.46\,\text{GB}$ peak GPU memory). At each replanning step, frozen visual and text encoders extract spatial features and cached instruction embeddings, and a lightweight latent world model predicts a future visual representation $\hat{u}_{t+T}$ in one pass, insulated via stop-gradient~\cite{driess2025ki,chen2026lawam}. Conditioned on pre-projected multimodal key-value (KV) caches, a compact stack of shared Transformer blocks iterates $L$ times to refine action velocities without adding parameters or requiring post-hoc distillation. Across cycles, \lwam{} carries over the unexecuted prefix of the previous chunk, aligns it to the updated robot state, and warm-starts flow integration at $t_{\text{warm}} > 0$ under fresh visual predictions, halving ODE evaluations within real-time control cycles.

We validate the same $0.2\text{B}$ architecture across single-arm LIBERO (40 tasks, 2,000 rollouts/setting), dynamic mid-grasp perturbations, 12 bimanual RoboTwin~2.0 tasks trained from scratch, and controlled depth-matched studies. Our main contributions are:
\begin{itemize}[leftmargin=1.4em, itemsep=2pt, topsep=2pt]
    \item \textbf{Looped Latent World Action Model (\lwam{}):} We couple explicit test-time latent future prediction and per-patch transition fusion with a weight-shared looped flow-matching Transformer and cached KV projections, achieving flexible inference depth without post-hoc distillation at $53\text{--}54\text{M}$ policy parameters ($0.46\,\text{GB}$ peak VRAM).
    \item \textbf{State-Aligned Warm-Start Closed-Loop Replanning:} We introduce an asynchronous prefix warm-start flow scheme that aligns carried-over relative joint targets to the updated robot state, cutting ODE steps and frame-to-action latency by $36\text{--}50\%$ while improving closed-loop accuracy and disturbance recovery.
    \item \textbf{Cross-Benchmark Accuracy, Scaling, and Efficiency:} Across LIBERO (97.7\% in 14.3\,ms, 98.0\% on Long), mid-grasp perturbations (87.0\% recovery, 100\,ms reaction delay), and from-scratch RoboTwin~2.0 (76.7\% in 27.0\,ms), \lwam{} outperforms larger VLA, depth-matched unrolled, and looped video-WAM baselines at a fraction of their parameter and memory cost.
\end{itemize}

\section{Related Work}
\label{sec:related}

\textbf{World Action Models.}
World Action Models couple future scene prediction with policy learning so action generation benefits from physical foresight~\cite{du2023unipi}. To avoid slow pixel-space video synthesis, latent predictive models~\cite{assran2023ijepa,bardes2024vjepa} predict compact visual representations instead. Notably, LaWAM~\cite{chen2026lawam} predicts endpoint visual features in a single pass and applies Knowledge Insulation~\cite{driess2025ki} to prevent action gradients from corrupting the world model, yet relies on a $2.3\text{B}$ vision-language backbone ($187\,\text{ms}$ per plan). \lwam{} retains explicit single-pass latent foresight while replacing the multi-billion backbone with a compact $0.2\text{B}$ weight-shared looped policy.

\textbf{Action-Chunking Policies and Real-Time Execution.}
Multi-step action chunking via Transformers~\cite{zhao2023act}, diffusion~\cite{chi2023diffusion,ze2024dp3}, or conditional flow matching~\cite{lipman2023flow,black2024pi0,intelligence2025pi05,kim2025openvlaoft,liu2025rdt} achieves strong accuracy on single-arm (LIBERO~\cite{liu2023libero}) and bimanual (RoboTwin~2.0~\cite{chen2025robotwin2}) manipulation. Real-Time Chunking (RTC)~\cite{black2025rtc} addresses open-loop lag asynchronously via inference-time flow inpainting over frozen imminent actions; however, RTC still integrates every replanned chunk from pure noise ($t{=}0$) without reducing ODE steps. By training on asynchronous prefix/suffix timestep schedules, \lwam{} warm-starts carried-over unexecuted actions at $t_{\text{warm}} > 0$—cutting ODE steps directly while refining the full chunk under updated visual predictions.

\textbf{Looped Transformers and Concurrent Looped WAMs.}
Weight-shared recurrent Transformers~\cite{dehghani2019universal,yang2024looped} decouple effective depth from parameter count. Most closely related is concurrent \textbf{LoopedWAM}~\cite{dao2026loopedwam}, which loops a 6-block core inside a two-expert Mixture-of-Transformers adapted from a pretrained $1.3\text{B}$ video diffusion model (\texttt{Wan2.1}), omits future prediction at test time, and requires a separate Stage-3 elastic self-distillation pass to avoid depth-truncation collapse ($94.9\%{\to}12.3\%$) while denoising every chunk from scratch ($t{=}0$). \textbf{\lwam{}} differs fundamentally along four axes: (1) it requires \emph{no video-diffusion pretraining} and actively executes a single-pass \emph{latent world model} $W_\omega$ with per-patch motion features at test time; (2) it uses $10.8{\times}$ fewer policy parameters ($53.9\text{M}$ vs.\ $584.5\text{M}$) and $4.5\text{--}5.8{\times}$ less peak GPU memory ($0.46\,\text{GB}$ vs.\ $2.05\text{--}2.68\,\text{GB}$); (3) skip-connected recurrent supervision yields \emph{flexible inference depth without post-hoc distillation} from a single Stage-2 checkpoint; and (4) asynchronous warm-start replanning halves ODE steps across closed-loop intervals without discarding prior trajectories.

\section{Method}
\label{sec:method}

This section summarizes our latent world-action background (\S\ref{sec:prelim}), then details the two core components of \lwam{}: the weight-shared Looped Action Transformer over latent transition features (\S\ref{sec:looped_expert}) and state-aligned warm-start closed-loop replanning (\S\ref{sec:warmstart}).

\begin{figure}[t]
\centering
\resizebox{\textwidth}{!}{%
\begin{tikzpicture}[
    font=\footnotesize\sffamily,
    zone/.style={rounded corners=5pt, line width=0.8pt},
    ztitle/.style={font=\scriptsize\sffamily\bfseries, anchor=west},
    box/.style={draw=slate!65, rounded corners=3pt, minimum height=0.76cm, align=center, inner sep=4pt, line width=0.65pt, font=\scriptsize\sffamily},
    frozen/.style={box, fill=white, draw=slate!50},
    wm/.style={box, fill=warmsoft, draw=warmaccent!85, line width=0.75pt},
    expert/.style={box, fill=white, draw=accent, line width=0.95pt},
    io/.style={box, fill=mintsoft, draw=mintaccent!85, line width=0.75pt},
    pill/.style={rounded corners=2.5pt, inner xsep=4.5pt, inner ysep=2pt, font=\tiny\sffamily\bfseries, align=center},
    arrow/.style={-{Stealth[length=2.0mm]}, line width=0.8pt, color=slate},
]
\draw[zone, fill=gray!4, draw=slate!40] (0.0, 0.05) rectangle (10.20, 3.92);
\node[ztitle, text=warmaccent] at (0.20, 3.64) {(a-1) Frozen Encoders \& Single-Pass Latent World Model \normalfont\scriptsize\textcolor{slate}{(once / cycle)}};

\node[io, minimum width=1.75cm] (obs) at (1.08, 2.45) {\textbf{RGB $o_t$}\\\& State $s_t$};
\node[frozen, minimum width=1.65cm] (vis) at (3.20, 2.45) {Frozen Vision\\$f_\psi \to u_t$};
\node[wm, minimum width=1.90cm] (prior) at (5.50, 2.45) {\textbf{Policy Prior}\\$p_\theta(u_t, \tilde{s}_t, e_l)$};
\node[wm, minimum width=2.25cm] (wmnode) at (8.10, 2.45) {\textbf{Latent WM $W_\omega$}\\$\hat{u}_{t+T}{=}W_\omega(u_t, \hat{z}_t)$};

\node[io, minimum width=1.75cm] (lang) at (1.08, 0.72) {\textbf{Instruction} $l$};
\node[frozen, minimum width=1.65cm] (text) at (3.20, 0.72) {Frozen Text\\$g_\xi \to e_l$};
\node[box, fill=white, draw=mintaccent!80, line width=0.75pt, minimum width=3.20cm, minimum height=0.80cm] (fuse) at (6.95, 0.72) {\textbf{Spatial Grounding \& Fusion}\\$[u_t;\; \sg[\hat{u}_{t+T}];\; \Delta]$};
\node[pill, fill=mintaccent, text=white, minimum width=0.95cm] (kv) at (9.52, 0.72) {Cached\\KV};

\node[pill, fill=warmaccent, text=white] (sgpill) at (8.10, 1.58) {Stop-Grad $\sg[\cdot]$};

\draw[arrow] (obs) -- (vis);
\draw[arrow] (vis) -- node[above, font=\tiny\sffamily]{$u_t$} (prior);
\draw[arrow] (prior) -- node[above, font=\tiny\sffamily]{$\hat{z}_t$} (wmnode);
\draw[arrow] (vis.north) -- ++(0, 0.28) -| node[pos=0.25, above, font=\tiny\sffamily]{$u_t$} (wmnode.north);
\draw[arrow] (lang) -- (text);
\draw[arrow] (text) -- node[below, font=\tiny\sffamily]{$e_l$ (cached)} (fuse);
\draw[arrow] ($(text.east)+(0.30,0)$) |- ($(prior.west)-(0,0.20)$);
\draw[arrow, color=warmaccent] (wmnode.south) -- (sgpill.north);
\draw[arrow, color=warmaccent] (sgpill.south) -- (8.10, 1.12);
\draw[arrow, color=mintaccent] (fuse.east) -- (kv.west);

\draw[zone, fill=accentsoft!65, draw=accent!80] (10.65, 0.05) rectangle (19.45, 3.92);
\node[ztitle, text=accent] at (10.85, 3.64) {(a-2) Weight-Shared Looped Action TF \normalfont\scriptsize\textcolor{slate}{($\times L$ loops / ODE step)}};

\node[expert, minimum width=1.65cm, minimum height=0.72cm] (xt) at (11.75, 0.72) {Noisy Chunk\\$x_{\mathbf{t}} \to h^{(0)}$};
\node[expert, fill=accent!10, minimum width=2.55cm, minimum height=1.12cm, line width=1.05pt] (blk) at (14.40, 1.56) {\textbf{Shared Stack $\mathcal{B}_\eta$}\\$M$ Alternate-DiT Blocks\\[1pt]{\tiny Cross-Attn to Cached KV}};
\node[box, fill=white, draw=accent!75, minimum width=4.85cm, minimum height=0.50cm, inner sep=3pt, font=\tiny\sffamily] (loopfb) at (14.40, 2.95) {\textbf{Repeat $\ell{=}1{\dots}L$:} $\operatorname{LN}(h^{(\ell)}) + \sigma(\gamma)\operatorname{LN}(h^{(0)}) + W_{\text{fb}}\sg[v^{(\ell)};\hat{a}^{(\ell)}]$};
\node[expert, minimum width=2.30cm, minimum height=0.80cm] (vhead) at (17.95, 1.82) {\textbf{Velocity Head}\\$v^{(\ell+1)}{=}v^{(\ell)}{+}\tanh(\alpha_\ell)\Delta v$};
\node[io, minimum width=2.30cm, minimum height=0.66cm] (act) at (17.95, 0.62) {\textbf{Refined Chunk}\\$\hat{a}_{t:t+T}$};

\draw[arrow, color=mintaccent, line width=0.9pt] (kv.east) -- ++(0.32, 0) |- ($(blk.west)+(0,0.18)$);
\draw[arrow, color=accent] (xt.north) |- ($(blk.west)-(0,0.22)$);
\coordinate (loopR) at ($(blk.north)+(0.75,0)$);
\coordinate (loopL) at ($(blk.north)+(-0.75,0)$);
\draw[arrow, color=accent, line width=0.95pt] (loopR) -- node[right, font=\tiny\sffamily\bfseries, text=accent]{$h^{(\ell)}$} (loopR |- loopfb.south);
\draw[arrow, color=accent, line width=0.95pt] (loopL |- loopfb.south) -- node[left, font=\tiny\sffamily\bfseries, text=accent]{$h_{\text{in}}^{(\ell)}$} (loopL);
\draw[arrow, color=accent] (blk.east |- vhead.west) -- (vhead.west);
\draw[arrow, color=mintaccent, line width=0.9pt] (vhead.south) -- node[right, font=\tiny\sffamily]{ODE} (act.north);

\draw[zone, fill=mintsoft!55, draw=mintaccent!70] (0.0, -1.68) rectangle (19.45, -0.22);
\node[ztitle, text=mintaccent] at (0.20, -0.52) {(a-3) State-Aligned Warm-Start Across Replanning Cycles};
\node[font=\scriptsize\sffamily, text=slate, anchor=west, align=left] at (0.20, -1.12) {Reuse $T{-}k$ unexecuted actions at $t_{\text{w}}{>}0$\\(skip denoising prefix from scratch)};

\node[font=\tiny\sffamily\bfseries, text=slate, anchor=east] at (6.75, -0.94) {Prev $\hat{a}^{\text{prev}}$:};
\draw[fill=gray!25, draw=slate!55, line width=0.5pt] (6.80, -1.16) rectangle (7.95, -0.72);
\node[font=\tiny\sffamily, text=slate] at (7.375, -0.94) {$1{\dots}k$ done};
\draw[fill=accent!82, draw=accent, line width=0.5pt] (7.95, -1.16) rectangle (10.55, -0.72);
\node[font=\tiny\sffamily\bfseries, text=white] at (9.25, -0.94) {$k{+}1{\dots}T$ unexecuted prefix};

\draw[arrow, color=accent, line width=0.95pt] (10.65, -0.94) -- node[above, font=\tiny\sffamily\bfseries, text=accent]{drop $k$, align to $s_{t+k}$} (12.60, -0.94);

\draw[fill=accent!82, draw=accent, line width=0.5pt] (12.70, -1.16) rectangle (15.15, -0.72);
\node[font=\tiny\sffamily\bfseries, text=white] at (13.925, -0.94) {$1{\dots}T{-}k$ prefix ($t_{\text{w}}{>}0$)};
\draw[fill=warmsoft, draw=warmaccent!85, line width=0.5pt] (15.15, -1.16) rectangle (16.45, -0.72);
\node[font=\tiny\sffamily\bfseries, text=warmaccent] at (15.80, -0.94) {$k$ new ($t{=}0$)};

\draw[arrow, color=accent, line width=0.95pt] (14.55, -0.70) -- (14.55, -0.38) -| (xt.south);
\draw[arrow, color=mintaccent, line width=0.9pt] (act.south) -- (17.95, -1.45) -| (9.25, -1.17);
\node[font=\tiny\sffamily\bfseries, text=mintaccent, anchor=west] at (18.08, -0.94) {store $\hat{a}^{\text{prev}}$};
\end{tikzpicture}%
}
\vspace{7pt}

\includegraphics[width=0.95\textwidth]{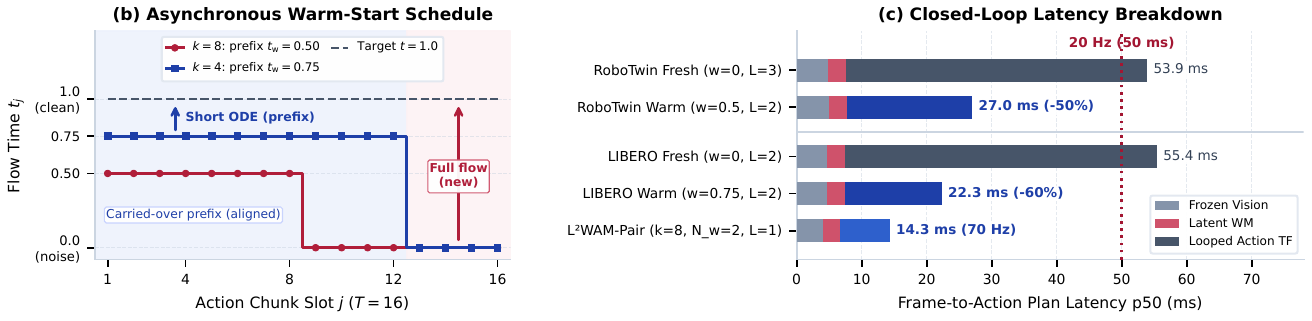}
\caption{\textbf{Overview of \lwam{} architecture, asynchronous warm-start flow, and latency profile.} (a) \emph{Top:} Three-stage execution flow separating per-cycle frozen encoding and single-pass latent foresight with cached KV projections (a-1), weight-shared looped action refinement over $L$ passes per ODE step (a-2), and state-aligned warm-start prefix carryover across consecutive replanning cycles (a-3). (b) Asynchronous flow schedule initializing the carried-over prefix at $t_{\text{w}}{>}0$ (short remaining ODE path) and newly revealed suffix slots at $t{=}0$ (Eq.~\ref{eq:warmstart}). (c) Frame-to-action p50 latency on a single desktop GPU showing $50\text{--}60\%$ speedup from warm-starting, keeping both LIBERO and RoboTwin~2.0 well within a $20\,\text{Hz}$ ($50\,\text{ms}$) control cycle.}
\label{fig:overview}
\end{figure}

\subsection{Preliminaries: Latent World-Action Modeling}
\label{sec:prelim}

We consider closed-loop visuomotor control from multimodal observations $o$ (multi-view RGB images and proprioceptive state $s \in \mathbb{R}^{d_s}$) and task instruction $l$, predicting a continuous action chunk $a_{1:T} \in \mathbb{R}^{T \times d_a}$ over horizon $T$ (physical duration $\tau$). For brevity, we omit the control-step subscript $t$ in \S\ref{sec:prelim}--\ref{sec:looped_expert}, writing $(o, o_T)$ and $(u, u_T)$ for $(o_t, o_{t+T})$ and $(u_t, u_{t+T})$. Following the endpoint factorization of latent world-action models~\cite{chen2026lawam}, we factorize joint future-action prediction into horizon prediction and future-conditioned control:
\begin{equation}
p(a_{1:T}, o_T \mid o, l) = p(o_T \mid o, l)\,p(a_{1:T} \mid o, l, o_T).
\label{eq:joint}
\end{equation}
To avoid pixel-space video synthesis, we operate in the spatial token space of frozen visual and text encoders $(f_\psi, g_\xi)$, writing $u = f_\psi(o) \in \mathbb{R}^{N_u \times D_v}$, $u_T = f_\psi(o_T) \in \mathbb{R}^{N_u \times D_v}$ (with 2D spatial and camera positional encodings), and cached instruction embeddings $e_l = g_\xi(l) \in \mathbb{R}^{N_l \times D_l}$.

\textbf{Stage-1 Latent World Model.}
Following~\cite{chen2026lawam}, an inverse-dynamics posterior $q_\phi(z \mid u, u_T)$ encodes observed transitions into a compact latent action $z \in \mathbb{R}^{K_z \times d_z}$, and a residual forward decoder $W_\omega(u, z) = u + \Delta_\omega(u, z)$ reconstructs $\tilde{u}_T$. An auxiliary state head $g(s, z) \to s_T$ encourages $z$ to capture embodied motion:
\begin{equation}
\mathcal{L}_{\text{Stage1}}
= \mathbb{E}\big[\|\tilde{u}_T - u_T\|_2^2 + \|g(s, z) - s_T\|_2^2\big]
+ \beta\,\mathbb{E}\big[D_{\text{KL}}\big(q_\phi(z \mid u, u_T) \,\|\, \mathcal{N}(0, I)\big)\big].
\label{eq:stage1_loss}
\end{equation}
After Stage~1, $g$ is discarded and $q_\phi$ is frozen to provide teacher latent actions $z$.

\textbf{Stage-2 Policy Prior and Knowledge Insulation.}
At deployment, $u_T$ is unavailable. Stage~2 trains a deterministic policy prior $p_\theta(\hat{z} \mid u, \tilde{s}, e_l)$ over multi-scale proprioceptive displacements $\tilde{s}_t = [s_t,\; \{s_t - s_{t-\delta}\}_{\delta \in \Delta}] \in \mathbb{R}^{(1+|\Delta|)d_s}$ (for a chosen offset set $\Delta \subset \mathbb{Z}_{>0}$) to predict $\hat{z}$, which $W_\omega$ decodes in one pass into $\hat{u}_T = W_\omega(u, \hat{z})$:
\begin{equation}
p(a_{1:T}, \hat{u}_T, \hat{z} \mid o, l)
= p_\theta(\hat{z} \mid o, l)\,p_\omega(\hat{u}_T \mid u, \hat{z})\,p_\eta(a_{1:T} \mid o, l, u, \sg[\hat{u}_T]).
\label{eq:lawam_factor}
\end{equation}
Applying Knowledge Insulation~\cite{driess2025ki,chen2026lawam} via stop-gradient $\sg[\hat{u}_T]$ prevents flow-matching action gradients from corrupting $W_\omega$ while preserving direct predictive supervision $\|\hat{u}_T - u_T\|_2^2$ and teacher alignment $\|\hat{z} - \sg[z]\|_2^2$.

\subsection{Weight-Shared Looped Action Transformer}
\label{sec:looped_expert}

Rather than pairing $W_\omega$ with a multi-billion-parameter VLM backbone, we design a compact \textbf{Looped Action Transformer} $p_\eta$ that decouples effective depth from parameter count by iterating $M$ shared blocks over cached multimodal projections.

\textbf{Spatial Grounding and Per-Patch Latent Transition Context.}
Executed \emph{once} per replanning cycle before ODE integration, a lightweight vision-language grounding stem fuses $K_q$ learnable semantic queries, instruction tokens $e_l$, and robot state $\tilde{s}$ with visual features via bidirectional cross-attention. For spatial dynamics conditioning, we either concatenate temporally embedded current and predicted-future tokens $[u_{\text{dyn}} + e_{\text{cur}}, \hat{u}_{\text{dyn}} + e_{\text{fut}}] \in \mathbb{R}^{2N_u \times d}$ or fuse a compact \textbf{per-patch transition representation} (\emph{\lwampair{}}):
\begin{equation}
c_{\text{dyn}} = W_{\text{pair}}\big[u;\; \sg[\hat{u}_T];\; \gamma_\Delta(\sg[\hat{u}_T] - u)\big] + e_{\text{pos}} \in \mathbb{R}^{N_u \times d},
\label{eq:pair_dyn}
\end{equation}
which explicitly exposes per-patch predicted feature motion $\sg[\hat{u}_T] - u$ while halving spatial cross-attention length from $2N_u$ to $N_u$.

\textbf{Skip-Connected Recurrent Velocity Refinement with Cached KV.}
We model continuous action chunks via conditional flow matching~\cite{lipman2023flow} with per-slot flow times $\mathbf{t} \in [0, 1]^T$ (broadcast over action dimensions), defining noisy chunks $x_{\mathbf{t}} = (\mathbf{1} - \mathbf{t}) \odot \epsilon + \mathbf{t} \odot a_{1:T}$ ($\epsilon \sim \mathcal{N}(0, I)$, target velocity $v^* = a_{1:T} - \epsilon$). Let $\mathcal{B}_\eta$ denote $M$ shared Alternate-DiT blocks~\cite{peebles2023dit}, each alternating AdaLN-Zero self-attention and cross-attention to semantic and spatial dynamics contexts. Crucially, cross-attention tensors $(\text{KV}_{\text{sem}}, \text{KV}_{\text{dyn}})$ are projected \emph{once} per plan and reused across all $L$ loops and ODE evaluations. To prevent activation drift across iterations, we formulate a \textbf{damped velocity-residual loop} over $\ell = 0, \dots, L-1$:
\begin{equation}
\begin{aligned}
h_{\text{in}}^{(\ell)} &= \operatorname{LN}(h^{(\ell)}) + \sigma(\gamma)\operatorname{LN}(h^{(0)}) + W_{\text{fb}}\sg\big[v^{(\ell)};\, \hat{a}^{(\ell)}\big], \\
h^{(\ell+1)} &= \mathcal{B}_\eta\big(h_{\text{in}}^{(\ell)},\; c_{\mathbf{t}} + e_{\text{loop}}^{(\ell)},\; \text{KV}_{\text{sem}},\; \text{KV}_{\text{dyn}}\big), \\
v^{(\ell+1)} &= v^{(\ell)} + \tanh(\alpha_\ell)\,\operatorname{Head}\big(h^{(\ell+1)},\; c_{\mathbf{t}} + e_{\text{loop}}^{(\ell)}\big),
\end{aligned}
\label{eq:loop}
\end{equation}
where $h^{(0)}$ embeds $x_{\mathbf{t}}$, $h_{\text{in}}^{(0)} = h^{(0)}$, $v^{(0)} = 0$, $\tanh(\alpha_0) \equiv 1$, $c_{\mathbf{t}}$ embeds per-slot flow time $\mathbf{t}$, and $\hat{a}^{(\ell)} = x_{\mathbf{t}} + (\mathbf{1} - \mathbf{t}) \odot v^{(\ell)}$ is the implied clean chunk after pass $\ell$. Here $\operatorname{LN}(h^{(\ell)})$ bounds recurrent norms, $\sigma(\gamma)\operatorname{LN}(h^{(0)})$ injects an initial-state skip connection to stabilize deep passes, $\tanh(\alpha_\ell)$ damps residual velocity updates, $e_{\text{loop}}^{(\ell)}$ encodes iteration index, and $W_{\text{fb}}\sg[v^{(\ell)}; \hat{a}^{(\ell)}]$ exposes kinematic errors to the next iteration.

\textbf{Flexible-Depth Loop Supervision.}
To support variable inference depth $L \in \{1, \dots, L_{\max}\}$ from a single checkpoint without post-hoc distillation, we match the recurrent objective to the training data regime. In large-data or pretrained regimes, we apply \emph{progressive velocity-residual supervision} with depth weights $w_\ell = \ell$:
\begin{equation}
\mathcal{L}_{\lwam}
= \lambda_{\text{distill}}\,\mathbb{E}\big[\|\hat{z} - \sg[z]\|_2^2\big]
+ \lambda_{\text{wm}}\,\mathbb{E}\big[\|\hat{u}_T - u_T\|_2^2\big]
+ \frac{\sum_{\ell=1}^{L_{\max}} \ell\,\mathbb{E}_{\mathbf{t},\epsilon}\big[\|v^{(\ell)} - (a_{1:T} - \epsilon)\|_2^2\big]}{\sum_{\ell=1}^{L_{\max}} \ell}.
\label{eq:stage2_loss}
\end{equation}
In low-data from-scratch regimes without pretraining, learnable residual gates $\alpha_\ell$ can shrink under deep supervision; we instead apply \emph{gate-free latent-state recurrence}, iterating $h_{\text{in}}^{(\ell)} = \operatorname{LN}(h^{(\ell)}) + \operatorname{LN}(h^{(0)})$ for $L$ passes with direct final-loop readout $v^{(L)} = \operatorname{Head}(h^{(L)}, c_{\mathbf{t}} + e_{\text{loop}}^{(L-1)})$ and sampling $L \sim p(L)$ over $\{1, \dots, L_{\max}\}$ per optimization step.

\subsection{Warm-Start Closed-Loop Replanning}
\label{sec:warmstart}

Executing $k < T$ actions before replanning leaves $T{-}k$ valid unexecuted actions from the previous chunk. Rather than regenerating all $T$ steps from pure noise ($t{=}0$), we introduce \textbf{asynchronous prefix warm-start flow} over per-slot flow times $\mathbf{t} \in [0, 1]^T$ (Figure~\ref{fig:overview}(b), Algorithm~\ref{alg:infer}). After refreshing $(u, \hat{u}_T)$ and cached $(\text{KV}_{\text{sem}}, \text{KV}_{\text{dyn}})$ from the latest observation, we initialize the $T{-}k$ carried-over unexecuted prefix actions $\tilde{a}_{1:T-k}$ at an intermediate flow time $t_{\text{warm}} \in (0, 1)$ and the $k$ newly revealed suffix slots from a low-temperature Gaussian prior $\epsilon_j \sim \mathcal{N}(0, \sigma_0^2 I)$ at $t_j = 0$:
\begin{equation}
x_j^{(0)} =
\begin{cases}
t_{\text{warm}}\,\tilde{a}_j + (1 - t_{\text{warm}})\,\epsilon_j, & 1 \le j \le T-k,\\
\epsilon_j, & T-k < j \le T.
\end{cases}
\label{eq:warmstart}
\end{equation}
When predicting chunk-start relative joint targets ($\Delta q_j = q_{t+j} - s_t$), the carried-over absolute prefix targets are re-referenced to the updated robot state $s_{t+k}$ before normalization so the warm-start trajectory remains physically aligned across replanning boundaries. All $T$ tokens are then integrated synchronously to $t_j = 1$ in $N_{\text{warm}} = \max(2, \lfloor(1 - t_{\text{warm}})N_{\text{steps}}\rceil)$ midpoint ODE steps with per-token step size $\Delta t_j = (1 - t_j)/N_{\text{warm}}$. Choosing the interval-matched schedule $t_{\text{warm}}(k) = 1 - k/T$ scales prior variance with elapsed physical time $k/T$ while halving ODE evaluations. During training, a fraction $p_{\text{async}} \in (0, 1)$ of mini-batches sample asynchronous prefix/suffix timesteps $\mathbf{t}$ so the velocity field handles both fresh ($t_{\text{warm}}{=}0$) and warm-started updates seamlessly. For strict cycle-time budgets, an optional Euler projection $x \leftarrow x + (\mathbf{1} - \mathbf{t}) \odot v_{\text{last}}$ guarantees bounded latency.

\begin{algorithm}[t]
\caption{Warm-Start Closed-Loop Control with \lwam{}}
\label{alg:infer}
\small
\begin{algorithmic}[1]
\REQUIRE Frozen encoders $(f_\psi, g_\xi)$, cached $e_l$, trained $(p_\theta, W_\omega, p_\eta)$, replanning interval $k$, loops $L$, warm-start $t_{\text{w}}$
\STATE $\hat{a}^{\text{prev}} \leftarrow \text{None}$
\FOR{control step $t = 0, 1, \dots, H_{\max}-1$}
    \IF{$t \bmod k = 0$}
        \STATE Observe $(o_t, s_t)$; extract $u_t \leftarrow f_\psi(o_t)$, $\hat{z}_t \leftarrow p_\theta(u_t, \tilde{s}_t, e_l)$, and $\hat{u}_{t+T} \leftarrow W_\omega(u_t, \hat{z}_t)$
        \STATE Pre-project and cache $(\text{KV}_{\text{sem}}, \text{KV}_{\text{dyn}})$ once from $(e_l, \tilde{s}_t, u_t, \sg[\hat{u}_{t+T}])$
        \IF{$\hat{a}^{\text{prev}} \neq \text{None}$ \AND $t_{\text{w}} > 0$}
            \STATE Carry over (and align to $s_t$ if $\Delta q$) unexecuted prefix $\tilde{a}_{1:T-k}$ from $\hat{a}^{\text{prev}}_{k+1:T}$; set $\mathbf{t} \leftarrow [t_{\text{w}}\mathbf{1}_{T-k};\, \mathbf{0}_k]$
            \STATE Initialize $x^{(0)}$ via Eq.~\eqref{eq:warmstart} with $\epsilon \sim \mathcal{N}(0, \sigma_0^2 I)$; set $N_{\text{ode}} \leftarrow \max(2, \lfloor(1 - t_{\text{w}})N_{\text{steps}}\rceil)$
        \ELSE
            \STATE Set $\mathbf{t} \leftarrow \mathbf{0}_T$, $x^{(0)} \leftarrow \epsilon \sim \mathcal{N}(0, \sigma_0^2 I)$, and $N_{\text{ode}} \leftarrow N_{\text{steps}}$
        \ENDIF
        \FOR{$m = 1, \dots, N_{\text{ode}}$}
            \STATE Compute refined velocity $v^{(L)}$ via $L$ shared loops using cached KV; advance $x$ via midpoint rule with $\Delta\mathbf{t} = (\mathbf{1} - \mathbf{t})/N_{\text{ode}}$
        \ENDFOR
        \STATE $\hat{a}^{\text{prev}} \leftarrow \operatorname{Clamp}(x, -1, 1)$; $\hat{a} \leftarrow \operatorname{Unnormalize}(\hat{a}^{\text{prev}})$
    \ENDIF
    \STATE Execute $\hat{a}[t \bmod k]$ on robot
\ENDFOR
\end{algorithmic}
\end{algorithm}

\section{Experiments}
\label{sec:exp}

\subsection{Benchmarks and Evaluation Protocol}
\label{sec:protocol}

\textbf{Unified $0.2\text{B}$ Backbone.}
Across both LIBERO and RoboTwin~2.0, we instantiate $f_\psi$ with frozen DINOv3 ViT-B/16~\cite{simeoni2025dinov3} ($D_v{=}768$, $14{\times}14$ patches per $224{\times}224$ view) and $g_\xi$ with the frozen CLIP ViT-B/32 text encoder~\cite{radford2021clip} ($63\text{M}$, $D_l{=}512$). Stage-1 $W_\omega$ uses width $384$, $4$ layers, and $K_z{=}4, d_z{=}64$ ($\beta{=}10^{-3}$). Stage-2 uses width $d{=}512$ ($8$ heads), a 2-layer grounding stem ($K_q{=}16$), and $M{=}2$ weight-shared action Transformer blocks ($L_{\max}{=}3$, $\lambda_{\text{distill}}{=}0.2, \lambda_{\text{wm}}{=}0.5$, $\gamma_\Delta{=}4$, $p_{\text{async}}{=}0.35$, EMA $0.999$), totaling $0.2\text{B}$ parameters ($53.1\text{--}54.2\text{M}$ trainable policy parameters; full hyperparameters in Appendix~\ref{app:arch}).

\textbf{Evaluation Protocol.}
Main tables explicitly separate \emph{Pretrained / Foundation Baselines} from \emph{Compact / From-Scratch Models}, report percentage-point deltas (\,pp\,), and measure all training and single-worker BF16 inference timings on a single desktop GPU (NVIDIA RTX~5090). On \textbf{LIBERO}~\cite{liu2023libero} (40 tasks $\times$ 50 official initial states = 2,000 rollouts/row, $20\,\text{Hz}$, $V{=}2$, $d_a{=}7$ Cartesian deltas, $T{=}16$, $\Delta{=}\{1\}$, progressive velocity-residual supervision), we follow LaWAM's single-checkpoint protocol (Stage-1/2 pretraining on 130 LIBERO tasks followed by unified 40-task fine-tuning). On \textbf{RoboTwin~2.0}~\cite{chen2025robotwin2} (12 representative bimanual tasks $\times$ 10 paired seeds = 120 scenes/row, $15\,\text{Hz}$, $V{=}3$, $d_a{=}14$ relative arm joints + absolute grippers, $T{=}16$, $\Delta{=}\{1,4,8,16\}$, gate-free latent-state recurrence), we select a balanced subset spanning precision pick-and-place, bimanual coordination, tool use, and articulated manipulation, train \emph{from scratch} on 50 demos/task (600 episodes), and evaluate via the official XPolicyLab / SAPIEN OptiX pipeline.

\subsection{Main Results on LIBERO}
\label{sec:libero}

Table~\ref{tab:libero_main} summarizes representative 4-suite LIBERO results (2,000 rollouts/row; full 16-configuration sweep in Appendix~\ref{app:libero_full}) alongside single-worker frame-to-action latency.

At $k{=}8$ ($t_{\text{w}}{=}0.5$), iterating shared blocks ($L{=}1{\to}2$) raises accuracy at zero parameter cost ($95.9\%{\to}96.6\%$ at $\sigma_0{=}0.5$, and $96.9\%$ at $\sigma_0{=}0.2$ in 29.4\,ms). Fusing per-patch visual motion (\emph{\lwampair{}}, Eq.~\ref{eq:pair_dyn}) lifts 4-suite success to 97.1\% at $N_{\text{warm}}{=}4$ (99.8\% Object in 19.7\,ms). Evaluating the exact same Stage-2 checkpoint with only $N_{\text{warm}}{=}2$ midpoint ODE steps—\emph{without any Stage-3 self-distillation}—maintains 96.9--97.7\% across all loop depths $L \in \{1, 2, 3\}$: $L{=}1$ reaches \textbf{97.7\%} (1,953/2,000; \textbf{98.0\% on Long}, surpassing $2.3\text{B}$ LaWAM by $+1.0$\,pp, $7\text{B}$ OpenVLA-OFT by $+3.5$\,pp, $3\text{B}$ $\pi_{0.5}$ by $+5.6$\,pp, and $0.58\text{B}$ LoopedWAM by $+7.9$\,pp) in \textbf{14.3\,ms} (69.9\,Hz), while $L{=}3$ reaches \textbf{97.6\%} (96.2\% Spatial, 97.0\% Long) in 24.4\,ms.

Under frequent closed-loop replanning ($k{=}4$, every 0.2\,s), regenerating chunks from scratch ($L{=}1, t_{\text{w}}{=}0.0$) drops to 88.3\% (33.1\,ms). Looping ($L{=}2, t_{\text{w}}{=}0.0$) raises every suite to 90.1\% ($+1.8$\,pp), warm-starting at $t_{\text{w}}{=}0.5$ reaches 92.3\%, and interval-matched warm-starting ($t_{\text{w}}{=}0.75$) reaches 94.8\%. Calibrating prior noise to $\sigma_0{=}0.2$ suppresses replanning jitter and lifts \lwam{} ($L{=}2, k{=}4, t_{\text{w}}{=}0.75$) to \textbf{96.0\%} ($+7.7$\,pp over from-scratch $L{=}1$) in \textbf{22.3\,ms}—well inside a single 50\,ms $20\,\text{Hz}$ cycle.

\begin{table}[t]
\centering
\caption{\textbf{LIBERO 4-Suite benchmark (SR in \%).} 500 rollouts/suite (2,000 rollouts/row) evaluated from a single unified $0.2\text{B}$ ($53\text{--}54\text{M}$ policy) checkpoint ($\sigma_0{=}0.5, N_{\text{steps}}{=}8$ unless noted; single-worker GPU latency; complete 16-row sweep in Appendix~\ref{app:libero_full}). $^*$Concurrent LoopedWAM~\cite{dao2026loopedwam} reports $0.58\text{B}$ policy params (excl.\ frozen video VAE/text encoder) and H100 latency. \textbf{Bold} / \underline{underlined}: best / second-best within each $k$-regime among \lwam{} rows.}
\label{tab:libero_main}
\small
\setlength{\tabcolsep}{4.3pt}
\begin{tabular}{lccccccc}
\toprule
\textbf{Method / Config ($L, k, t_{\text{w}}$)} & \textbf{Spatial} & \textbf{Object} & \textbf{Goal} & \textbf{Long} & \textbf{Avg (\%)} & \textbf{p50 (ms)} & \textbf{p95 (ms)} \\
\midrule
\multicolumn{8}{l}{\textit{\textbf{Reference Baselines (2D Policy, Foundation VLAs, \& Video/Latent WAMs)}}} \\
Diffusion Policy~\cite{chi2023diffusion} & 78.3 & 92.5 & 68.3 & 50.5 & 72.4 & -- & -- \\
LoopedWAM (0.58B$^*$)~\cite{dao2026loopedwam} & 96.9 & 99.5 & 97.9 & 90.1 & 96.1 & 91.8$^*$ & -- \\
LoopedWAM-E ($K_a{=}2, N{=}2$)~\cite{dao2026loopedwam} & 97.8 & 99.1 & 97.8 & 89.2 & 96.0 & 27.6$^*$ & -- \\
$\pi_{0.5}$ (3B)~\cite{intelligence2025pi05} & 98.8 & 98.2 & 98.0 & 92.4 & 96.9 & -- & -- \\
OpenVLA-OFT (7B)~\cite{kim2025openvlaoft} & 97.6 & 98.4 & 97.9 & 94.5 & 97.1 & -- & -- \\
LaWAM (2.3B)~\cite{chen2026lawam} & 99.4 & 99.6 & 98.4 & 97.0 & 98.6 & 187.0 & -- \\
\midrule
\multicolumn{8}{l}{\textit{\textbf{\lwam{} ($0.2\text{B}$ Total / $53\text{--}54\text{M}$ Policy, Zero-Distillation Unified Checkpoint, $k{=}8$)}}} \\
\lwam{} ($L{=}1, k{=}8, t_{\text{w}}{=}0.0$) & 93.8 & \underline{99.6} & 96.8 & 92.2 & 95.6 & 32.3 & 38.4 \\
\lwam{} ($L{=}2, k{=}8, t_{\text{w}}{=}0.5$) & \textbf{96.2} & 98.8 & 97.0 & 94.2 & 96.6 & 29.4 & 37.2 \\
\lwam{} ($L{=}2, k{=}8, t_{\text{w}}{=}0.5, \sigma_0{=}0.2$) & 94.0 & 99.2 & \textbf{97.8} & 96.4 & 96.9 & 29.4 & 37.2 \\
\lwampair{} ($L{=}1, k{=}8, t_{\text{w}}{=}0.5, \sigma_0{=}0.2$) & 94.8 & \textbf{99.8} & \underline{97.6} & 96.2 & 97.1 & \underline{19.7} & \underline{20.6} \\
\oursrow \textbf{\lwampair{} ($L{=}1, k{=}8, t_{\text{w}}{=}0.5, N_{\text{w}}{=}2, \sigma_0{=}0.2$)} & 95.2 & \underline{99.6} & \textbf{97.8} & \textbf{98.0} & \textbf{97.7} & \textbf{14.3} & \textbf{15.0} \\
\oursrow \textbf{\lwampair{} ($L{=}3, k{=}8, t_{\text{w}}{=}0.5, N_{\text{w}}{=}2, \sigma_0{=}0.2$)} & \textbf{96.2} & 99.4 & \underline{97.6} & \underline{97.0} & \underline{97.6} & 24.4 & 25.4 \\
\midrule
\multicolumn{8}{l}{\textit{\textbf{\lwam{} ($0.2\text{B}$, Short-Interval Closed-Loop Replanning $k{=}4$)}}} \\
\lwam{} ($L{=}1, k{=}4, t_{\text{w}}{=}0.0$) & 83.2 & 94.4 & 90.6 & 84.8 & 88.3 & 33.1 & 38.3 \\
\lwam{} ($L{=}2, k{=}4, t_{\text{w}}{=}0.0$) & 84.2 & 97.2 & 92.0 & 86.8 & 90.1 & 55.4 & 66.0 \\
\lwam{} ($L{=}3, k{=}4, t_{\text{w}}{=}0.5$) & 87.4 & 97.4 & 95.2 & 89.2 & 92.3 & 46.1 & 53.5 \\
\lwam{} ($L{=}3, k{=}4, t_{\text{w}}{=}0.75$) & \underline{93.6} & \textbf{99.0} & \underline{96.2} & \underline{90.2} & \underline{94.8} & \underline{30.0} & \underline{34.2} \\
\oursrow \textbf{\lwam{} ($L{=}2, k{=}4, t_{\text{w}}{=}0.75, \sigma_0{=}0.2$)} & \textbf{94.6} & \underline{98.6} & \textbf{98.2} & \textbf{92.6} & \textbf{96.0} & \textbf{22.3} & \textbf{26.0} \\
\bottomrule
\end{tabular}
\end{table}

\subsection{Closed-Loop Recovery Under Dynamic Perturbations}
\label{sec:perturb}

To evaluate real-time disturbance recovery, we displace the target object horizontally by $4.0\,\text{cm}$ mid-grasp ($t{=}26$) across 100 paired trials spanning Spatial and Object during $20\,\text{Hz}$ ($50\,\text{ms}$) execution (Table~\ref{tab:perturbation}; qualitative rollout comparison in Figure~\ref{fig:rollouts}(a--b)). Replanning at $k{=}4$ cuts physical reaction delay $3.0{\times}$ relative to $k{=}8$ (100\,ms vs.\ 300\,ms). However, running $L{=}2$ or $L{=}3$ from scratch ($t_{\text{w}}{=}0.0$) exceeds the $50\,\text{ms}$ cycle period and triggers early single-step projection, dropping perturbed success to $78.0\% \pm 4.1\%$ and $76.0\% \pm 4.3\%$. Pairing multi-loop refinement with warm-starting restores timely execution (26.9--46.1\,ms) and lifts perturbed recovery to $86.0\% \pm 3.5\%$ ($L{=}3, t_{\text{w}}{=}0.5$, $+10.0$\,pp, $+15/{-}5$ paired rescues, exact paired $p{=}0.041$) and \textbf{$87.0\% \pm 3.4\%$} ($L{=}3, t_{\text{w}}{=}0.75, \sigma_0{=}0.2$, $+11.0$\,pp, $+15/{-}4$ paired rescues, $p{=}0.019$, scaling monotonically from 80.0\% at $L{=}1$ and 82.0\% at $L{=}2$).

\begin{table}[t]
\centering
\caption{\textbf{Closed-loop recovery under mid-grasp object perturbations.} $4.0\,\text{cm}$ horizontal displacement at $t{=}26$ across 100 paired trials (Spatial \& Object, $20\,\text{Hz}$ real-time execution). $\Delta$ compares each warm-started run against its matched same-$(L, k)$ from-scratch ($t_{\text{w}}{=}0$) baseline.}
\label{tab:perturbation}
\small
\setlength{\tabcolsep}{4pt}
\begin{tabular}{lccccc}
\toprule
\textbf{Config ($L, k, t_{\text{w}}$)} & \textbf{Unperturbed (\%)} & \textbf{Perturbed (\%)} & \textbf{$\Delta$ vs.\ $t_{\text{w}}{=}0$ (pp)} & \textbf{React Delay (ms)} & \textbf{Plan p50 (ms)} \\
\midrule
$L{=}1, k{=}8, t_{\text{w}}{=}0.0$ & 94.0 & 88.0 & -- & 300.0 & 32.3 \\
$L{=}3, k{=}8, t_{\text{w}}{=}0.0$ & 98.0 & 80.0 & -- & 300.0 & 53.8 \\
$L{=}3, k{=}8, t_{\text{w}}{=}0.5$ & 97.0 & 84.0 & $+4.0$ & 300.0 & 41.8 \\
\midrule
$L{=}1, k{=}4, t_{\text{w}}{=}0.0$ & 85.0 & 85.0 & -- & \textbf{100.0} & 33.1 \\
$L{=}2, k{=}4, t_{\text{w}}{=}0.0$ & 90.0 & 78.0 & -- & 100.0 & 55.4 \\
$L{=}3, k{=}4, t_{\text{w}}{=}0.0$ & 88.0 & 76.0 & -- & 100.0 & 55.8 \\
$L{=}2, k{=}4, t_{\text{w}}{=}0.5$ & 92.0 & 81.0 & $+3.0$ & \textbf{100.0} & 30.8 \\
\oursrow \textbf{$L{=}3, k{=}4, t_{\text{w}}{=}0.5$} & 92.0 & \underline{86.0} & $\underline{+10.0}$ & \textbf{100.0} & 46.1 \\
\oursrow \textbf{$L{=}3, k{=}4, t_{\text{w}}{=}0.75$ ($\sigma_0{=}0.2$)} & \textbf{97.0} & \textbf{87.0} & $\mathbf{+11.0}$ & 150.0 & \textbf{26.9} \\
\bottomrule
\end{tabular}
\end{table}

\subsection{Main Results on RoboTwin 2.0}
\label{sec:robotwin}

Table~\ref{tab:robotwin_main} evaluates our unified $0.2\text{B}$ checkpoint ($M{=}2$ shared blocks, $54.2\text{M}$ policy parameters, $\Delta q$ relative arm joint targets with state-aligned warm-start replanning, $\Delta{=}\{1,4,8,16\}$ proprioceptive history, 60k steps) trained completely from scratch on 12 representative bimanual RoboTwin~2.0 tasks (600 demos total; full per-task breakdown in Figure~\ref{fig:pertask}(a) and Appendix~\ref{app:robotwin_tasks}).

\begin{figure}[t]
\centering
\includegraphics[width=\textwidth]{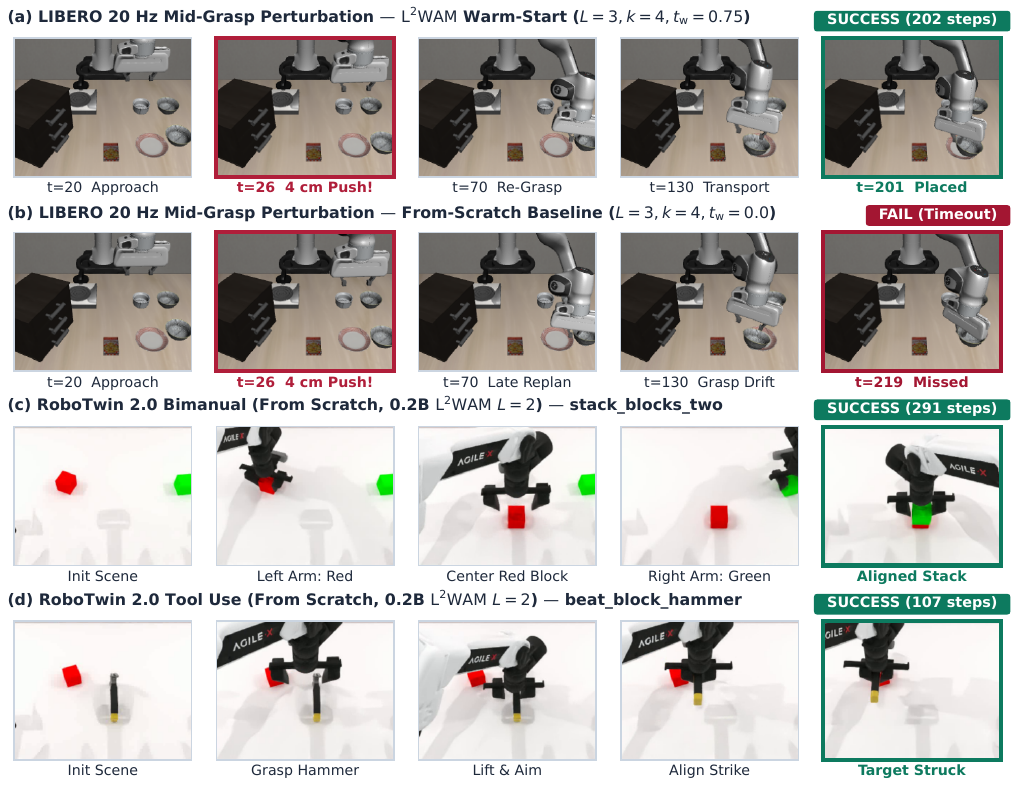}
\caption{\textbf{Qualitative closed-loop rollouts on LIBERO perturbations and RoboTwin~2.0 bimanual tasks.} (a--b) Paired $20\,\text{Hz}$ mid-grasp perturbation (\emph{pick up the black bowl next to the plate and place it on the plate}, $4.0\,\text{cm}$ horizontal push at $t{=}26$): warm-started \lwam{} ($L{=}3, k{=}4, t_{\text{w}}{=}0.75$) stays within the $50\,\text{ms}$ control cycle, re-grasps the displaced bowl, and completes placement cleanly, whereas from-scratch replanning ($t_{\text{w}}{=}0.0$) exceeds $50\,\text{ms}$ and stalls off-target. (c--d) From-scratch $0.2\text{B}$ \lwam{} ($L{=}2, k{=}8, t_{\text{w}}{=}0.5$) executing coordinated bimanual stacking (\emph{stack\_blocks\_two}) and tool manipulation (\emph{beat\_block\_hammer}) in SAPIEN OptiX.}
\label{fig:rollouts}
\end{figure}

Three findings mirror LIBERO directly: (1) \emph{Closed-loop replanning beats open-loop chunking}: halving the interval from $k{=}16$ ($62.5\% \pm 4.4\%$) to $k{=}8$ ($t_{\text{w}}{=}0.0$) raises 12-task success by $+12.5$\,pp to $75.0\% \pm 4.0\%$ (90/120, $+24/{-}9$ paired, $p{=}0.014$), with large gains on \emph{handover block} ($20\%{\to}60\%$) and \emph{lift pot} ($30\%{\to}60\%$); (2) \emph{Fixed-parameter looping improves accuracy}: at $k{=}8, t_{\text{w}}{=}0.5$, iterating the 2 shared blocks from $L{=}1$ ($70.0\% \pm 4.2\%$, 19.9\,ms) to \textbf{$L{=}2$} (4 effective blocks, \textbf{27.0\,ms}, 37\,Hz) lifts success by $+6.7$\,pp ($+14/{-}6$ paired) to \textbf{$76.7\% \pm 3.9\%$} (92/120; $+14.2$\,pp over open-loop, $+27/{-}10$ paired, $p{=}0.0076$)—reaching 100\% on four tasks and lifting \emph{beat block hammer} ($60\%{\to}90\%$) and \emph{stack blocks two} ($60\%{\to}80\%$, Figure~\ref{fig:rollouts}(c--d)); and (3) \emph{State-aligned warm-starting improves both speed and accuracy}: warm-started $L{=}2$ surpasses fresh replanning ($L{=}3, k{=}8, t_{\text{w}}{=}0.0$: 75.0\%, 53.9\,ms) while halving total latency ($-49.9\%$, $53.9{\to}27.0$\,ms; Action Transformer $-59.8\%$). As on LIBERO, $L{=}2$ is the bias-variance optimum for $M{=}2$ blocks under 50 demos/task, while $L{=}3$ (70.8\%) slightly over-refines.

Against 50-task RoboTwin~2.0 Clean reference averages~\cite{chen2025robotwin2} under the matched 50 demos/task budget, our from-scratch $0.2\text{B}$ 12-task policy (76.7\%) compares strongly with 2D DP (28.0\%), ACT (29.7\%), $1.2\text{B}$ RDT (34.5\%), $3\text{B}$ $\pi_0$ (46.4\%), and 3D DP3 (55.2\%). For completeness, Table~\ref{tab:robotwin_main} also lists high-data pretrained 50-task references ($\pi_{0.5}$ at 82.7\% Clean and LoopedWAM at 92.1\% Clean, both trained with 550 demos/task—$11{\times}$ more demonstrations per task—and large robot or video-diffusion pretraining~\cite{dao2026loopedwam}).

\begin{table}[t]
\centering
\caption{\textbf{RoboTwin 2.0 bimanual benchmark (SR in \%).} $^{\dagger}$50-task Clean averages under 50 demos/task~\cite{chen2025robotwin2}; $^{\ddagger}$50-task Clean averages trained on 550 demos/task (50 clean + 500 rand.) with robot or video-diffusion pretraining~\cite{dao2026loopedwam}. \lwam{} evaluates one unified $0.2\text{B}$ ($54.2\text{M}$ policy, $M{=}2$ shared blocks, $\Delta q$ relative arm joints) checkpoint trained from scratch (50 demos/task) over 12 tasks $\times$ 10 paired seeds (120 scenes/row, Midpoint-6, $\sigma_0{=}0.2$, single-GPU closed-loop latency).}
\label{tab:robotwin_main}
\small
\setlength{\tabcolsep}{4.5pt}
\begin{tabular}{lccccc}
\toprule
\textbf{Method / Config ($L, k, t_{\text{w}}$)} & \textbf{Params} & \textbf{Solved} & \textbf{Avg (\%)} & \textbf{p50 (ms)} & \textbf{p95 (ms)} \\
\midrule
\multicolumn{6}{l}{\textit{\textbf{Pretrained Multi-Task Baselines (50-Task Clean Reference)}}} \\
RDT~\cite{liu2025rdt}$^{\dagger}$ / $\pi_0$~\cite{black2024pi0}$^{\dagger}$ (50 demos/task) & 1.2B / 3B & -- & 34.5 / 46.4 & -- & -- \\
$\pi_{0.5}$~\cite{intelligence2025pi05}$^{\ddagger}$ / LoopedWAM~\cite{dao2026loopedwam}$^{\ddagger}$ (550 demos/task) & 3B / 0.58B$^*$ & -- & 82.7 / 92.1 & -- & -- \\
\midrule
\multicolumn{6}{l}{\textit{\textbf{From-Scratch Single-Task Baselines (50-Task Clean Ref$^{\dagger}$, 50 demos/task)}}} \\
DP~\cite{chi2023diffusion} / ACT~\cite{zhao2023act}$^{\dagger}$ (2D RGB) & $\sim$0.1B & -- & 28.0 / 29.7 & -- & -- \\
DP3~\cite{ze2024dp3}$^{\dagger}$ (3D Point Cloud) & $\sim$0.01B & -- & 55.2 & -- & -- \\
\midrule
\multicolumn{6}{l}{\textit{\textbf{\lwam{} (From Scratch, 50 demos/task, Unified 12-Task Policy, 3-Cam 2D RGB+Lang)}}} \\
\lwam{} ($L{=}3, k{=}16, t_{\text{w}}{=}0.0$, Open-Loop) & 0.2B & 75/120 & 62.5 & 54.1 & 69.2 \\
\lwam{} ($L{=}3, k{=}8, t_{\text{w}}{=}0.0$, Fresh Replan) & 0.2B & \underline{90/120} & \underline{75.0} & 53.9 & 67.2 \\
\lwam{} ($L{=}1, k{=}8, t_{\text{w}}{=}0.5$) & 0.2B & 84/120 & 70.0 & \textbf{19.9} & \textbf{32.2} \\
\oursrow \textbf{\lwam{} ($L{=}2, k{=}8, t_{\text{w}}{=}0.5$)} & \textbf{0.2B} & \textbf{92/120} & \textbf{76.7} & \underline{27.0} & \underline{41.1} \\
\lwam{} ($L{=}3, k{=}8, t_{\text{w}}{=}0.5$) & 0.2B & 85/120 & 70.8 & 34.0 & 51.1 \\
\bottomrule
\end{tabular}
\end{table}

\section{Scaling, Ablations, and Efficiency Studies}
\label{sec:analysis}

\begin{figure}[t]
\centering
\includegraphics[width=\textwidth]{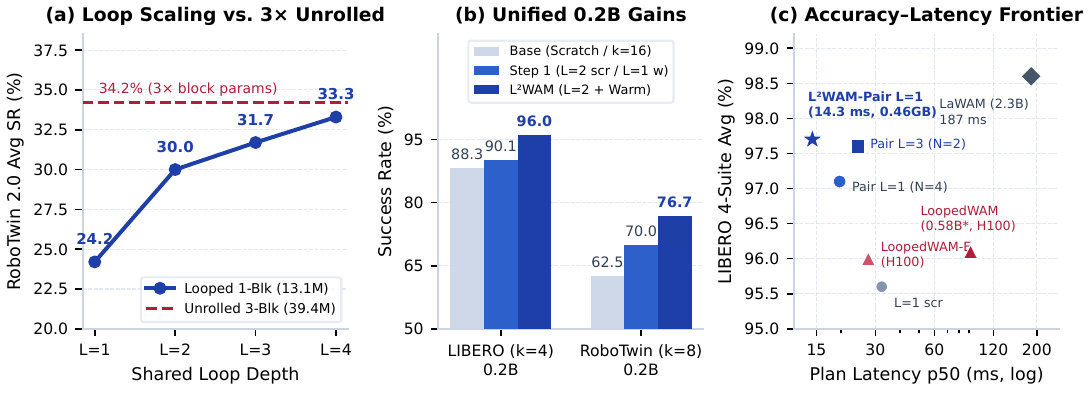}
\caption{\textbf{Loop scaling, depth-matched efficiency, and accuracy--latency frontier.} (a) Controlled 16k-step RoboTwin~2.0 study ($k{=}4, t_{\text{w}}{=}0.75$): single-block \lwam{} ($13.1\text{M}$ block) scales monotonically from 24.2\% to 33.3\% ($+9.2$\,pp) and recovers 97.5\% of a $3{\times}$-larger depth-matched unrolled baseline ($39.4\text{M}$ block, 34.2\%). (b) Unified $0.2\text{B}$ ($M{=}2$) gains from combining looping and warm-starting across LIBERO ($k{=}4$) and RoboTwin~2.0 ($k{=}8$). (c) LIBERO 4-suite accuracy vs.\ log-scale latency showing zero-distillation \lwampair{} at 14.3--24.4\,ms ($97.7\%$, $0.46\,\text{GB}$ peak VRAM) outperforming $0.58\text{B}$ LoopedWAM/LoopedWAM-E (H100) and approaching $2.3\text{B}$ LaWAM (187\,ms).}
\label{fig:scaling}
\end{figure}

\subsection{Fixed-Parameter Loop Scaling and Depth-Matched Efficiency}
\label{sec:scaling}

To separate weight-sharing efficiency from training duration, Figure~\ref{fig:scaling}(a) compares 16k-step RoboTwin~2.0 policies under short-interval replanning ($k{=}4, t_{\text{w}}{=}0.75$, 4-step Euler ODE, absolute joints). Iterating a single $13.1\text{M}$ shared block ($0.19\text{B}$ total / $36.8\text{M}$ policy) improves 12-task success monotonically with zero added parameters: \textbf{24.2\% ($L{=}1$) $\to$ 30.0\% ($L{=}2$) $\to$ 31.7\% ($L{=}3$) $\to$ 33.3\% ($L{=}4$)} ($+9.2$\,pp, $+37.9\%$ relative; 15 paired rescues vs.\ 4 regressions; 12.9--16.9\,ms closed-loop). Against a depth-matched \textbf{Unrolled-WAM} ($M{=}3$ unshared blocks, $39.4\text{M}$ block parameters—$3.0{\times}$ larger) achieving 34.2\% (41/120), the single-block looped model at $L{=}4$ (40/120) recovers \textbf{97.5\%} of unrolled accuracy with $3{\times}$ fewer action-block parameters and $29\%$ less peak VRAM ($0.37$ vs.\ $0.52\,\text{GB}$).

\subsection{Core System Ablations}
\label{sec:ablations}

\begin{figure}[t]
\centering
\includegraphics[width=\textwidth]{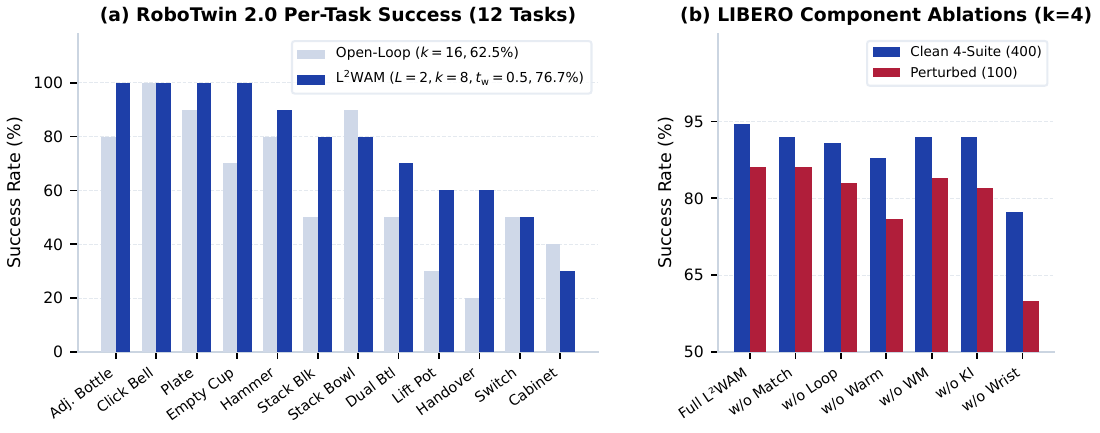}
\caption{\textbf{Per-task RoboTwin~2.0 gains and LIBERO component ablations.} (a) Paired per-task comparison on RoboTwin~2.0 showing broad gains from closed-loop warm-start looping ($L{=}2, k{=}8, t_{\text{w}}{=}0.5$, 76.7\%) over open-loop chunking ($k{=}16$, 62.5\%). (b) LIBERO short-interval ($k{=}4$) component ablations over 400 clean rollouts ($t_{\text{w}}{=}0.75$) and 100 perturbation trials ($t_{\text{w}}{=}0.5$).}
\label{fig:pertask}
\end{figure}

Figure~\ref{fig:pertask} and Table~\ref{tab:core_ablations} summarize paired design ablations across LIBERO and RoboTwin~2.0:
\begin{itemize}[leftmargin=1.4em, itemsep=2pt, topsep=2pt]
    \item \textbf{World Model and Gradient Insulation (LIBERO):} Removing future prediction ($W_\omega$) lowers short-interval clean accuracy by $-2.5$\,pp ($-4.0$\,pp on Long over 2,000 rollouts) and perturbed recovery by $-2.0$\,pp. Disabling stop-gradient insulation leaks action gradients into $W_\omega$, raising visual prediction error by $+25\%$ and dropping Spatial by $-6.0$\,pp (perturbed $-4.0$\,pp).
    \item \textbf{Damped Looping and Warm-Start Schedule (LIBERO):} Removing loop-boundary normalization and $\tanh(\alpha_\ell)$ damping (Eq.~\ref{eq:loop}) in \emph{\lwampair{}} across 2,000 rollouts causes large undamped velocity jumps ($\|v^{(2)}{-}v^{(1)}\|/\|v^{(1)}\|{=}51\%$), lowering $L{=}2$ success by $-1.7$\,pp ($97.1\%{\to}95.4\%$). Dropping warm-starting at $k{=}4$ cuts clean success by $-6.7$\,pp and perturbed recovery by $-10.0$\,pp.
    \item \textbf{Relative Joint Targets, Multi-Scale History, and Resolution (RoboTwin~2.0):} Reverting our unified $M{=}2$ relative-joint model (76.7\%) to $M{=}1$ absolute joints (40k) lowers accuracy by $-8.3$\,pp to 68.3\% (\emph{stack blocks two} $80\%{\to}20\%$, \emph{lift pot} $60\%{\to}30\%$). Removing multi-scale history $\Delta{=}\{1,4,8,16\}$ and 2-layer grounding drops accuracy to 40.0\%. Raising visual resolution to $320{\times}320$ (1,200 tokens) overfits pose-diverse tasks under 50 demos/task (58.3\%), and over-concentrating evaluation noise to $\sigma_0{=}0.05$ on the 16k base induces multimodal averaging on symmetric grasps ($40.0\%{\to}35.8\%$).
\end{itemize}

\begin{table}[t]
\centering
\caption{\textbf{Core system design ablations across LIBERO and RoboTwin~2.0 (SR in \%).} Paired differences ($\Delta = \text{Variant} - \text{Base}$ in percentage points) over identical initial states and evaluation seeds.}
\label{tab:core_ablations}
\footnotesize
\setlength{\tabcolsep}{4.5pt}
\resizebox{\textwidth}{!}{%
\begin{tabular}{llccc}
\toprule
\textbf{Ablation (Variant vs.\ Base)} & \textbf{Benchmark / Metric} & \textbf{Base} & \textbf{Variant} & \textbf{$\Delta$ (pp)} \\
\midrule
\multicolumn{5}{l}{\textit{\textbf{LIBERO Architecture \& Control Ablations}}} \\
w/o Warm-Start ($t_{\text{w}}{=}0.0$ vs.\ $0.75/0.5$) & LIBERO $k{=}4$ (Clean / Perturbed) & \textbf{94.5 / 86.0} & 87.8 / 76.0 & $-6.7$ / $-10.0$ \\
w/o Transformer Looping ($L{=}1$ vs.\ $L{=}3$) & LIBERO $k{=}4$ (Clean / Perturbed) & \textbf{94.5 / 86.0} & 90.8 / 83.0 & $-3.7$ / $-3.0$ \\
w/o Interval-Matched $t_{\text{w}}$ ($0.5$ vs.\ $0.75$) & LIBERO $k{=}4$ (Clean / Spatial) & \textbf{94.5 / 95.0} & 92.0 / 88.0 & $-2.5$ / $-7.0$ \\
w/o World Model $W_\omega$ (no $\hat{u}_T$) & LIBERO $k{=}4$ (Clean / Perturbed) & \textbf{94.5 / 86.0} & 92.0 / 84.0 & $-2.5$ / $-2.0$ \\
w/o Stop-Gradient Insulation (no $\sg$) & LIBERO $k{=}4$ (Spatial / Perturbed) & \textbf{95.0 / 86.0} & 89.0 / 82.0 & $-6.0$ / $-4.0$ \\
w/o Wrist Camera (third-person only) & LIBERO $k{=}4$ (Clean / Long / Pert.) & \textbf{94.5 / 86.0 / 86.0} & 77.3 / 52.0 / 60.0 & $-17.2$ / $-34.0$ / $-26.0$ \\
w/o Loop Damping ($\operatorname{LN} + \tanh$, Eq.~\ref{eq:loop}) & LIBERO Pair $k{=}8$ (2,000 rollouts, $L{=}2$) & \textbf{97.1} & 95.4 & $-1.7$ \\
\midrule
\multicolumn{5}{l}{\textit{\textbf{RoboTwin 2.0 Representation, Capacity, \& Inference Ablations (120 Paired Scenes)}}} \\
$M{=}1$ Absolute Joints (40k) vs.\ $M{=}2$ $\Delta q$ (60k) & RoboTwin $k{=}8, t_{\text{w}}{=}0.5$ & \textbf{76.7} & 68.3 & $-8.3$ \\
High-Res $320{\times}320$ (1,200 tok.) vs.\ $224{\times}224$ ($M{=}1$) & RoboTwin $k{=}8, t_{\text{w}}{=}0.5$ & \textbf{68.3} & 58.3 & $-10.0$ \\
w/o Multi-Scale Hist \& VL-2 (16k Base vs.\ $M{=}1$ 40k) & RoboTwin $k{=}8, t_{\text{w}}{=}0.5$ & \textbf{68.3} & 40.0 & $-28.3$ \\
Over-Concentrated Prior ($\sigma_0{=}0.05$ vs.\ $0.2$, 16k) & RoboTwin $k{=}8, t_{\text{w}}{=}0.5$ & \textbf{40.0} & 35.8 & $-4.2$ \\
Single-Block Looped ($L{=}4$) vs.\ 3-Block Unrolled (16k) & RoboTwin $k{=}4, t_{\text{w}}{=}0.75$ ($3{\times}$ fewer blk) & 34.2 & \textbf{33.3} & $-0.8$ \\
\bottomrule
\end{tabular}%
}
\end{table}

\subsection{Inference Latency, Memory Footprint, and Deployment Efficiency}
\label{sec:efficiency}

Table~\ref{tab:efficiency} breaks down parameter counts, isolated peak GPU VRAM, and end-to-end single-GPU latency across frozen vision, single-pass $W_\omega$, and the Looped Action Transformer. Because visual features and multimodal KV caches are computed once per replanning cycle, warm-starting cuts the dominant ODE integration time directly: on LIBERO, zero-distillation \emph{\lwampair{}} achieves \textbf{97.7\%} at \textbf{14.3\,ms} (69.9\,Hz) using only \textbf{0.46\,GB} peak GPU VRAM ($0.70\,\text{GB}$ with CLIP text resident); on RoboTwin~2.0, $0.2\text{B}$ \lwam{} reaches 76.7\% at \textbf{27.0\,ms} (37.0\,Hz, $2.0{\times}$ faster than fresh replanning) in \textbf{0.47\,GB} peak VRAM.

\begin{table}[t]
\centering
\caption{\textbf{Parameter footprint, peak GPU VRAM, and frame-to-action latency breakdown (BF16, $B{=}1$).} Frozen DINOv3 ViT-B/16 ($85.6\text{M}$) + CLIP text ($63.2\text{M}$) account for $148.8\text{M}$ shared parameters across \lwam{} rows. Peak VRAM reports isolated GPU allocation after instruction caching (matching LoopedWAM~\cite{dao2026loopedwam}, text encoder excluded; all-resident \lwam{} with CLIP text is $0.61\text{--}0.70\,\text{GB}$). $^*$Reported H100 measurements~\cite{dao2026loopedwam}.}
\label{tab:efficiency}
\footnotesize
\setlength{\tabcolsep}{4pt}
\resizebox{\textwidth}{!}{%
\begin{tabular}{lcccccccc}
\toprule
\textbf{Model / Mode} & \textbf{Total / Policy (Blk)} & \textbf{VRAM (GB)} & \textbf{Vis (ms)} & \textbf{WM (ms)} & \textbf{Loop-TF (ms)} & \textbf{p50 (ms)} & \textbf{p95 (ms)} & \textbf{Max Hz} \\
\midrule
LaWAM~\cite{chen2026lawam} (LIBERO) & 2.3B / 2.3B & -- & -- & -- & -- & 187.0 & -- & 5.3 \\
LoopedWAM~\cite{dao2026loopedwam} (LIBERO, $K_a{=}4, N{=}10$) & -- / 584.5M$^*$ & 2.05$^*$ & -- & -- & -- & 91.8$^*$ & -- & 10.9$^*$ \\
LoopedWAM-E~\cite{dao2026loopedwam} (LIBERO, $K_a{=}2, N{=}2$) & -- / 584.5M$^*$ & 2.68$^*$ & -- & -- & -- & 27.6$^*$ & -- & 36.2$^*$ \\
Unrolled-WAM 3-Blk (RoboTwin, $k{=}4$) & 0.21B / 63.1M (39.4M) & 0.52 & 4.5 & 2.8 & 6.2 & 15.0 & 25.7 & 66.7 \\
\midrule
\oursrow \lwampair{} (LIBERO, $L{=}1, N_{\text{w}}{=}2$) & 0.2B / 53.9M (26.3M) & \textbf{0.46} & 4.0 & 2.6 & 7.4 & \textbf{14.3} & \textbf{15.0} & \textbf{69.9} \\
\lwampair{} (LIBERO, $L{=}3, N_{\text{w}}{=}2$) & 0.2B / 53.9M (26.3M) & \textbf{0.46} & 4.1 & 2.7 & 17.3 & 24.4 & 25.4 & 41.0 \\
\lwampair{} (LIBERO, $L{=}1, N_{\text{w}}{=}4$) & 0.2B / 53.9M (26.3M) & \textbf{0.46} & 4.7 & 2.7 & 12.3 & 19.7 & 20.6 & 50.8 \\
\lwam{} (LIBERO, $L{=}2, k{=}4, 0.75$) & 0.2B / 53.1M (26.3M) & \textbf{0.46} & 4.7 & 2.7 & 14.9 & 22.3 & 26.0 & 44.8 \\
\midrule
\lwam{} (RoboTwin, $L{=}3, k{=}8, 0.0$) & 0.2B / 54.2M (26.3M) & 0.47 & 4.8 & 2.8 & 44.0 & 53.9 & 67.2 & 18.6 \\
\lwam{} (RoboTwin, $L{=}1, k{=}8, 0.5$) & 0.2B / 54.2M (26.3M) & 0.47 & 4.9 & 2.9 & 10.8 & 19.9 & 32.2 & 50.3 \\
\oursrow \lwam{} (RoboTwin, $L{=}2, k{=}8, 0.5$) & 0.2B / 54.2M (26.3M) & 0.47 & 4.9 & 2.9 & 17.7 & \textbf{27.0} & \textbf{41.1} & \textbf{37.0} \\
\lwam{} 1-Blk (RoboTwin, $L{=}4, k{=}4, 0.75$) & 0.19B / 36.8M (13.1M) & \textbf{0.37} & 4.5 & 2.8 & 9.6 & 16.9 & 26.5 & 59.2 \\
\bottomrule
\end{tabular}%
}
\end{table}

\FloatBarrier
\section{Conclusion}
\label{sec:conclusion}

We presented \textbf{\lwam{}} (\emph{Looped Latent World Action Models}), a compact $0.2\text{B}$ architecture ($53\text{--}54\text{M}$ policy; $0.46\,\text{GB}$ peak VRAM) that combines single-pass latent visual prediction, weight-shared iterative action refinement, and state-aligned warm-start closed-loop replanning. Across single-arm LIBERO (97.7\% in 14.3\,ms, 98.0\% on Long), mid-grasp perturbations (87.0\% recovery, 100\,ms reaction delay), and bimanual RoboTwin~2.0 trained from scratch (76.7\% in 27.0\,ms), \lwam{} demonstrates that compact latent foresight, weight-shared looping, and warm-start flow reuse deliver strong closed-loop manipulation accuracy at real-time speed on a single desktop GPU.

\textbf{Limitations and Future Work.}
First, our latent world model predicts a single endpoint representation at horizon $\tau$; predicting multi-horizon intermediate subgoals may further improve occluded articulated tasks such as cabinet placement. Second, very large abrupt scene changes may benefit from adaptively lowering $t_{\text{warm}}$ based on visual prediction residuals. Finally, physical-robot deployment and dynamic human-disturbance trials on hardware are currently underway to validate sim-to-real transfer under the same $20\,\text{Hz}$ real-time control loop.

\bibliographystyle{IEEEtran}
\bibliography{references}

\clearpage
\appendix

\section{Architecture and Training Details}
\label{app:arch}

Table~\ref{tab:hyperparams} summarizes the complete architecture and optimization settings for our unified $0.2\text{B}$ \lwam{} checkpoints across LIBERO and RoboTwin~2.0. All models are trained in BF16 on a single desktop GPU using AdamW (weight decay $10^{-4}$ on 2D+ weights, $0$ on 1D norms/biases/gates), cosine learning-rate decay with linear warmup, gradient norm clipping at $1.0$, and EMA decay $0.999$. For LIBERO, demonstrations use gripper-aware no-op filtering, 4-step zero-arm/hold-gripper terminal padding, temporally consistent $90\text{--}100\%$ random crop and $\pm 10\%$ brightness/contrast jitter across $(o_t, o_{t+T})$, and $0.5\%\text{--}99.5\%$ quantile action normalization. For RoboTwin~2.0, we train directly on the 600 clean demonstrations (12 tasks $\times$ 50 demos) using exact min/max ($\pm 0.05$\,rad margin) normalization on relative arm joint deltas and $[0, 1]$ on normalized grippers.

\begin{table}[h]
\centering
\caption{\textbf{Architecture and training hyperparameters} for our unified $0.2\text{B}$ \lwam{} checkpoints on LIBERO and RoboTwin~2.0.}
\label{tab:hyperparams}
\footnotesize
\setlength{\tabcolsep}{4.5pt}
\begin{tabular}{lll}
\toprule
\textbf{Hyperparameter} & \textbf{LIBERO (4 Suites, 40 Tasks)} & \textbf{RoboTwin 2.0 (12 Bimanual Tasks)} \\
\midrule
Frozen Vision / Text Encoders & DINOv3 ViT-B/16 ($224^2$) / CLIP ViT-B/32 & DINOv3 ViT-B/16 ($224^2$) / CLIP ViT-B/32 \\
Camera Views $V$ / Action Dim $d_a$ & $V{=}2$ (3rd + wrist) / $d_a{=}7$ (EE delta) & $V{=}3$ (head + 2 wrists) / $d_a{=}14$ ($\Delta q$ + grip) \\
Chunk Horizon $T$ / Control Rate & $T{=}16$ / $20\,\text{Hz}$ ($\tau{=}0.80\,\text{s}$) & $T{=}16$ / $15\,\text{Hz}$ ($\tau{=}1.07\,\text{s}$) \\
Proprioceptive History $\Delta$ & $\{1\}$ (1-step velocity) & $\{1, 4, 8, 16\}$ (multi-scale displacements) \\
Stage-1 World Model $W_\omega$ & 4 layers, width $384$, $K_z{=}4, d_z{=}64, \beta{=}10^{-3}$ & 4 layers, width $384$, $K_z{=}4, d_z{=}64, \beta{=}10^{-3}$ \\
Stage-2 Grounding / Action TF & 2-layer VL ($K_q{=}16$), $M{=}2$ shared ($d{=}512$) & 2-layer VL ($K_q{=}16$), $M{=}2$ shared ($d{=}512$) \\
Loop Recurrence / Depth $L_{\max}$ & Damped velocity residual, $L_{\max}{=}3$ & Gate-free latent recurrence, $p(L){=}[0.25,0.35,0.40]$ \\
Loss Weights / Async Warm Ratio & $\lambda_{\text{distill}}{=}0.2, \lambda_{\text{wm}}{=}0.5$, $p_{\text{async}}{=}0.35$ & $\lambda_{\text{distill}}{=}0.2, \lambda_{\text{wm}}{=}0.5$, $p_{\text{async}}{=}0.35$ \\
Training Steps (Stage 1 / Stage 2) & 25k / 45k pretrain (130 tasks) + 45k FT & 12k / 60k from scratch (600 demos) \\
Optimizer / LR / Batch / ODE & AdamW, $3{\to}1.2{\times}10^{-4}$, $B{=}64$, Midpoint-8 & AdamW, $3{\times}10^{-4}$, $B{=}64$, Midpoint-6 \\
\bottomrule
\end{tabular}
\end{table}

\section{Per-Task RoboTwin 2.0 Results and Failure Analysis}
\label{app:robotwin_tasks}

Table~\ref{tab:robotwin_pertask} reports the complete per-task success rates for our unified $0.2\text{B}$ RoboTwin~2.0 checkpoint across all five evaluation modes in Table~\ref{tab:robotwin_main}. Closed-loop warm-start looping ($L{=}2$) excels on contact-rich alignment, tool manipulation, and bimanual pickup (\emph{beat block hammer} $90\%$, \emph{stack blocks two} $80\%$, four tasks at $100\%$). Remaining failures concentrate on deeply occluded articulated placement (\emph{put object cabinet} $30\%$) and fine knob rotation (\emph{turn switch} $50\%$), where single-endpoint visual foresight lacks intermediate contact waypoints and $L{=}3$ slightly over-refines under 50 demos/task.

\begin{table}[h]
\centering
\caption{\textbf{Per-task RoboTwin 2.0 success rates (\%)} for the unified $0.2\text{B}$ ($M{=}2, \Delta q$, 60k) checkpoint across 10 paired seeds per task (120 scenes per column).}
\label{tab:robotwin_pertask}
\small
\begin{tabular}{lccccc}
\toprule
\textbf{Task} & \textbf{$L{=}3, k{=}16, 0.0$} & \textbf{$L{=}3, k{=}8, 0.0$} & \textbf{$L{=}1, k{=}8, 0.5$} & \textbf{$L{=}2, k{=}8, 0.5$} & \textbf{$L{=}3, k{=}8, 0.5$} \\
\midrule
\texttt{adjust\_bottle} & 80.0 & 100.0 & 100.0 & \textbf{100.0} & 100.0 \\
\texttt{beat\_block\_hammer} & 80.0 & 90.0 & 60.0 & \textbf{90.0} & 70.0 \\
\texttt{click\_bell} & 100.0 & 100.0 & 100.0 & \textbf{100.0} & 100.0 \\
\texttt{handover\_block} & 20.0 & 60.0 & 60.0 & \textbf{60.0} & 60.0 \\
\texttt{lift\_pot} & 30.0 & 60.0 & \textbf{70.0} & 60.0 & 60.0 \\
\texttt{pick\_dual\_bottles} & 50.0 & 70.0 & 60.0 & \textbf{70.0} & 60.0 \\
\texttt{place\_container\_plate} & 90.0 & 100.0 & 80.0 & \textbf{100.0} & 90.0 \\
\texttt{place\_empty\_cup} & 70.0 & 100.0 & 90.0 & \textbf{100.0} & 100.0 \\
\texttt{put\_object\_cabinet} & 40.0 & 30.0 & \textbf{40.0} & 30.0 & 30.0 \\
\texttt{stack\_blocks\_two} & 50.0 & 70.0 & 60.0 & \textbf{80.0} & 40.0 \\
\texttt{stack\_bowls\_two} & 90.0 & 80.0 & \textbf{90.0} & 80.0 & \textbf{90.0} \\
\texttt{turn\_switch} & 50.0 & 40.0 & 30.0 & \textbf{50.0} & \textbf{50.0} \\
\midrule
\oursrow \textbf{Average (12 Tasks)} & 62.5 & \underline{75.0} & 70.0 & \textbf{76.7} & 70.8 \\
\bottomrule
\end{tabular}
\end{table}

\section{Extended LIBERO Zero-Distillation Operating-Point Matrix}
\label{app:libero_full}

For completeness, Table~\ref{tab:libero_extended} reports all additional 2,000-rollout LIBERO configurations omitted from main Table~\ref{tab:libero_main} for brevity, confirming smooth flexible-depth inference across loop depths $L \in \{1, 2, 3\}$, ODE budgets $N_{\text{warm}} \in \{2, 4\}$, and replanning intervals $k \in \{4, 8\}$ without post-hoc distillation.

\begin{table}[h]
\centering
\caption{\textbf{Extended LIBERO 4-Suite operating points (2,000 rollouts/row)} from the same unified $0.2\text{B}$ checkpoints without post-hoc distillation.}
\label{tab:libero_extended}
\small
\setlength{\tabcolsep}{4.5pt}
\begin{tabular}{lccccccc}
\toprule
\textbf{Config ($L, k, t_{\text{w}}$)} & \textbf{Spatial} & \textbf{Object} & \textbf{Goal} & \textbf{Long} & \textbf{Avg (\%)} & \textbf{p50 (ms)} & \textbf{p95 (ms)} \\
\midrule
\lwam{} ($L{=}1, k{=}8, t_{\text{w}}{=}0.5$) & 94.4 & 99.0 & 96.6 & 93.6 & 95.9 & 20.4 & 26.1 \\
\lwam{} ($L{=}3, k{=}8, t_{\text{w}}{=}0.5$) & 95.2 & \textbf{99.6} & 97.4 & 92.8 & 96.3 & 41.8 & 49.1 \\
\lwampair{} ($L{=}2, k{=}8, t_{\text{w}}{=}0.5, N_{\text{w}}{=}4, \sigma_0{=}0.2$) & \textbf{95.6} & 99.2 & 97.4 & 96.0 & \textbf{97.1} & 29.0 & 30.7 \\
\lwampair{} ($L{=}3, k{=}8, t_{\text{w}}{=}0.5, N_{\text{w}}{=}4, \sigma_0{=}0.2$) & 95.4 & 98.8 & \textbf{97.8} & 95.0 & 96.8 & 38.4 & 45.2 \\
\lwampair{} ($L{=}2, k{=}8, t_{\text{w}}{=}0.5, N_{\text{w}}{=}2, \sigma_0{=}0.2$) & 94.2 & 99.4 & 96.4 & \textbf{97.6} & 96.9 & \textbf{19.7} & \textbf{21.0} \\
\lwam{} ($L{=}2, k{=}4, t_{\text{w}}{=}0.5$) & 87.8 & 98.6 & 96.0 & 86.0 & 92.1 & 30.8 & 38.5 \\
\bottomrule
\end{tabular}
\end{table}

\end{document}